\documentclass[letterpaper]{article} % DO NOT CHANGE THIS
\usepackage{aaai2027}  % DO NOT CHANGE THIS
\usepackage[hyphens]{url}  % DO NOT CHANGE THIS
\usepackage{graphicx} % DO NOT CHANGE THIS
\usepackage{natbib}  % DO NOT CHANGE THIS AND DO NOT ADD ANY OPTIONS TO IT
\usepackage{caption} % DO NOT CHANGE THIS AND DO NOT ADD ANY OPTIONS TO IT
\usepackage{algorithm}
\usepackage{algorithmic}
\usepackage{multirow}

\usepackage{newfloat}
\usepackage{listings}
\DeclareCaptionStyle{ruled}{labelfont=normalfont,labelsep=colon,strut=off} % DO NOT CHANGE THIS
\floatstyle{ruled}
\newfloat{listing}{tb}{lst}{}
\floatname{listing}{Listing}

\usepackage{booktabs}
\usepackage{enumitem}
\usepackage{amsmath}
\usepackage{amssymb}

\title{HAVE: A Hierarchical and Fine-Grained Evaluation Framework for Text-to-Audio-Visual Generation}
\author{
    Chunnan Shang\textsuperscript{\rm 1},
    Xue Yang\textsuperscript{\rm 2},
    Wenjie Zhou\textsuperscript{\rm 2},
    Yuanyang Li\textsuperscript{\rm 1},
    Jianshan Zhao\textsuperscript{\rm 2},
    Pengfei Zhang\textsuperscript{\rm 2},\\
    En Lin\textsuperscript{\rm 2},
    Haijun Li\textsuperscript{\rm 2},
    Longyue Wang\textsuperscript{\rm 2},
    Weihua Luo\textsuperscript{\rm 2},
    Gaoang Wang\textsuperscript{\rm 1}\corresponding,
    Hongwei Wang\textsuperscript{\rm 1}\corresponding
}
\affiliations{
    \textsuperscript{\rm 1}Zhejiang University, Hangzhou, China\\
    \textsuperscript{\rm 2}Alibaba Group, Hangzhou, China\\
    chunnan.22@intl.zju.edu.cn, gaoangwang@intl.zju.edu.cn, hongweiwang@intl.zju.edu.cn
}

\begin{document}

\maketitle

\begin{abstract}

Recent advances in text-to-audio-visual (T2AV) synthesis introduce complex cross-modal dependencies, making T2AV evaluation more challenging than video-only evaluation. Existing approaches tend to emphasize either specialized evaluation scenarios with limited generalizability or general-purpose assessment with insufficient capability-level decomposition, where multiple distinct capabilities are subsumed under broad criteria and approximated by coarse-grained proxy metrics. Such criteria conflate different aspects of T2AV quality, making it difficult to identify the specific capability dimensions in which a model succeeds or underperforms. To address these limitations, we propose \textbf{HAVE} (\textbf{H}ierarchical \textbf{A}udio-\textbf{V}isual \textbf{E}valuation), a fine-grained and sample-adaptive framework for systematic T2AV diagnosis. HAVE  decomposes T2AV capabilities into 25 explicit dimensions across four domains. Each dimension is assessed by a dedicated evaluator, instantiated either as a task-specific model or as a scorer based on a multimodal large language model. Evaluators developed or adapted in HAVE are calibrated against expert annotations to align with human judgments. Since not every dimension is applicable to every generated sample, HAVE further employs an evaluation agent to automatically identify the relevant dimensions and invoke the corresponding evaluators, reducing the need for costly manual dimension selection and enabling scalable evaluation for the future. The resulting dimension-level scores are synthesized into a diagnostic report that profiles the model's capability-specific strengths and weaknesses. By revealing nuanced performance patterns that remain obscured by aggregated metrics, HAVE provides interpretable and actionable guidance for future model refinement. The code is available at \url{https://github.com/scn-00/HAVE}.

\end{abstract}

\section{Introduction}

Recent advances in text-to-video generation~\cite{blattmann2023stable,kong2024hunyuanvideo} have rapidly extended to text-to-audio-visual (T2AV) synthesis~\cite{deepmind_veo3_2025,tongyi_wan2_6_2025,sora2_2025}, where models are expected to generate not only realistic video but also temporally synchronized audio. Compared with video-only generation, T2AV synthesis introduces more complex evaluation requirements. A generated sample must exhibit high quality within both the audio and visual modalities, maintain coherent cross-modal correspondence in temporal, semantic, perceptual, and plausible aspects, and remain faithful to the input conditions. As T2AV models continue to evolve rapidly, reliable and diagnostic evaluation is essential for fairly comparing different systems, identifying their capability-specific strengths and failure modes, and providing actionable guidance for subsequent model development.

Existing T2AV evaluation largely follows two directions. The first develops scenario-specific protocols for tasks such as multi-speaker dialogues~\cite{zhou2026mtavgbench}, physics-grounded generation~\cite{xie2025phyavbench,Cui2026DoJA}, and music and dance synthesis~\cite{Yang2026TMDBenchAM}. While offering diagnostic insights locally, these methods lack the broad coverage required for open-domain T2AV assessment. The second introduces general-purpose evaluation methods that assess multiple aspects of generated audio-visual content through multidimensional or multi-granular metric suites~\cite{hua2025vabench,cao2025t2avcompass,Zhou2026AVGenBenchAT}. However, these approaches typically suffer from insufficient capability-level decomposition. For instance, a broad quality like audio-visual consistency is often represented by a temporal synchronization metric (e.g., Synchformer~\cite{Iashin2024SynchformerES}), despite encompassing distinct aspects such as spatial consistency, action consistency, subject consistency, and audio-visual plausibility. Consequently, these coarse-grained criteria provide limited diagnostic value, as they cannot identify the specific capability responsible for a model's success or failure. Moreover, these methods lack extensibility to samples beyond the predefined benchmark, as they provide no mechanism for automatically selecting applicable evaluators. For new samples, users must either run the entire metric suite or manually determine which criteria should be applied.

\begin{figure*}
  \centering
  \includegraphics[width=1\linewidth]{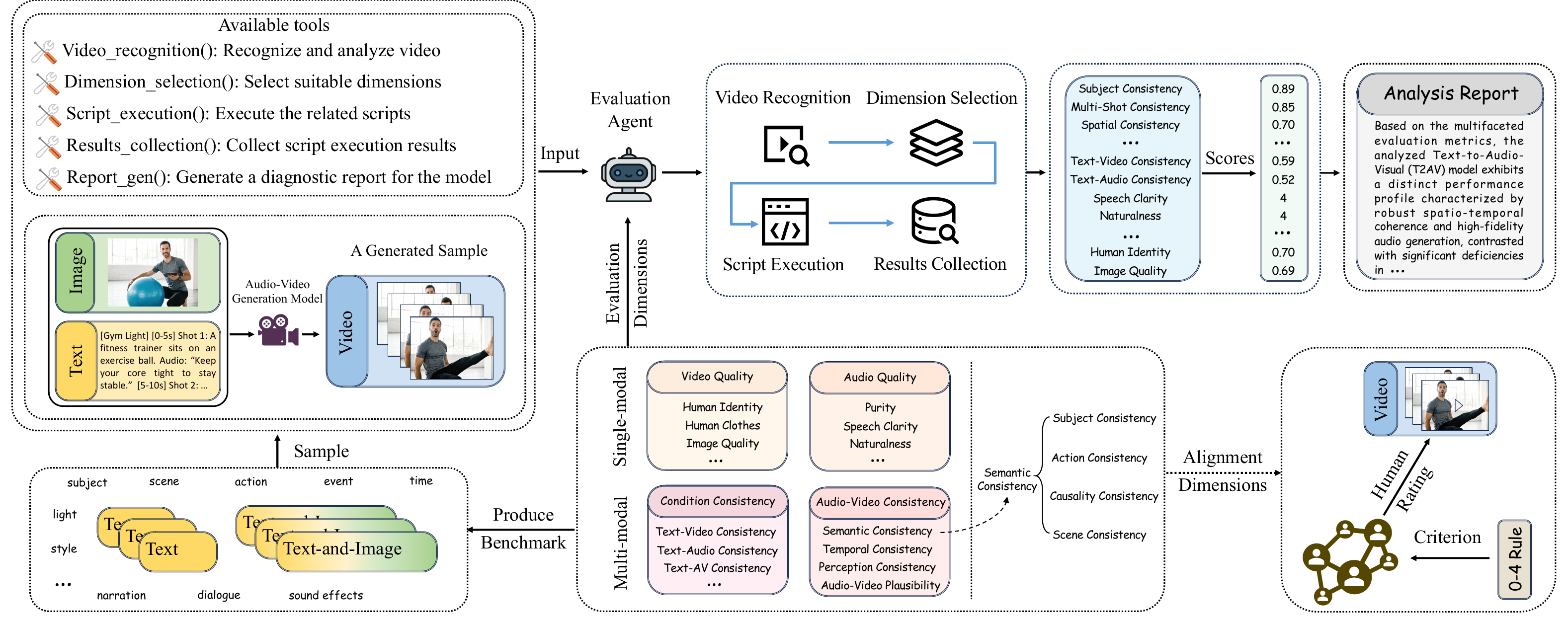}
  \caption{HAVE Overview. We first establish 25 fine-grained evaluation dimensions, which serve as the foundation for constructing a targeted benchmark suite. From this suite, an expert-annotated subset is curated to calibrate the developed or adapted evaluators, ensuring strict alignment with human perception. Finally, all the evaluators are integrated into an adaptive evaluation pipeline, where a routing agent dynamically assesses each sample across relevant dimensions to generate an analysis report.}
 \label{fig:1}
\end{figure*}

To tackle these, we introduce {\bf HAVE} ({\bf H}ierarchical {\bf A}udio-{\bf V}isual {\bf E}valuation), a fine-grained T2AV evaluation framework. HAVE organizes T2AV capabilities into 25 explicit dimensions across four complementary domains (audio quality, video quality, audio-video consistency, and condition consistency) and assigns each dimension a dedicated evaluator, instantiated as either a task-specific model or a large multimodal model-based scorer. In contrast to existing multidimensional frameworks, this design aligns the granularity of the operational evaluator with that of the capability being assessed, preventing distinct failure sources from being conflated under a broad proxy metric. HAVE further employs an evaluation agent to determine which dimensions are applicable to each generated sample and selectively invoke the corresponding evaluators, enabling the framework to generalize beyond a fixed benchmark without requiring manual criterion selection. The resulting dimension-level assessments are consolidated into a diagnostic profile that exposes capability-specific strengths and weaknesses, thereby supporting more interpretable model comparison and targeted improvement.

In summary, our key contributions are as follows:
\begin{itemize}[leftmargin=2em]

\item \textbf{Hierarchical and fine-grained evaluation framework.} We introduce HAVE, which decomposes T2AV evaluation into 25 dimensions across four domains. This hierarchy isolates specific aspects often conflated by broad metrics, enabling precise generation evaluation.

\item \textbf{Dedicated evaluators and expert-guided calibration.} We assign a task-specific or multimodal large language model-based evaluator to each dimension and calibrate evaluators developed or adapted in HAVE using expert annotations to align them with human judgments.

\item \textbf{Sample-adaptive evaluation agent.} We develop an agent that dynamically identifies applicable dimensions for each sample and invokes the relevant evaluators, minimizing manual effort and computational overhead.

\item \textbf{Analysis report.} HAVE consolidates dimension-level results into a report, analyzing model-specific strengths and weaknesses.

\end{itemize}

\section{Related Work}

{\bf Scenario-Specific T2AV Evaluation.} Several recent studies develop specialized evaluation protocols for particular T2AV application scenarios. MTAVG-Bench~\cite{zhou2026mtavgbench} targets multi-talker dialogues, assessing speaker identity, turn-taking, social dynamics, and audio-visual alignment. PhyAVBench~\cite{xie2025phyavbench} probes audio-physics grounding, verifying if sounds reflect changing object properties and acoustic conditions. AV-Phys Bench~\cite{Cui2026DoJA} further evaluates multimodal physical commonsense in generation, while TMD-Bench~\cite{Yang2026TMDBenchAM} measures fine-grained rhythm-motion correspondence in music-dance synthesis.

While effective in these targeted settings, their scenario-specific criteria limit their applicability to diverse and open-domain T2AV generation. In contrast, HAVE establishes a domain-independent capability hierarchy applicable to heterogeneous audio-visual content.

{\bf General-Purpose T2AV Evaluation.} Complementing the depth of scenario-specific protocols, recent studies propose general-purpose frameworks for broader T2AV evaluation. VABench~\cite{hua2025vabench} adopts a hybrid evaluator suite that combines specialist models for measurable audio-visual properties with MLLM-based judgments for holistic and sample-specific assessment. T2AV-Compass~\cite{cao2025t2avcompass} introduces a taxonomy-driven, dual-level framework, coupling objective metrics with prompt-decomposed MLLM checklists for instruction following and perceptual realism. AVGen-Bench~\cite{Zhou2026AVGenBenchAT} instead organizes evaluation around diverse user-oriented tasks and employs a multi-granular protocol that integrates specialist evidence with MLLM reasoning.

\begin{table*}[t]
  \small % 缩小一号字体，使表格更精致
  \setlength{\tabcolsep}{5pt} % 略微缩窄列间距
  \renewcommand{\arraystretch}{1.2}

  % c: 第一列居中(竖排文字不需要指定宽度)
  % p{2.6cm}, p{3.2cm}: 子类和维度列，固定宽度自动换行
  % p{8.5cm}: 描述列，分配最大宽度以容纳长句
  % l: 指标列，左对齐
    \resizebox{1\textwidth}{!}{
  \begin{tabular}{@{} c l l l l @{}}
  
    \toprule
    \textbf{Domain} & \textbf{Sub-category} & \textbf{Dimension} & \textbf{Description} & \textbf{Main Evaluator} \\
    \midrule
    
    % ==========================================
    % Domain 1: Video Quality (8 Dimensions)
    % ==========================================
    \multirow{5}{*}{\rotatebox{90}{\begin{tabular}{@{}c@{}}\textbf{Video} \\ \textbf{Quality}\end{tabular}}} 
    & \multirow{2}{2.6cm}{Intra-frame Quality} 
    & Image Quality $\uparrow$~\cite{huang2024vbench}& Quality of individual frames, including clarity, sharpness, and so on. & MUSIQ \\
    & & Aesthetic Quality $\uparrow$~\cite{huang2024vbench}& Visual appeal of frames, considering composition, lighting, and so on. & LAION Aesthetic Predictor \\
    \cmidrule{2-5}
    & \multirow{3}{3.5cm}{Inter-frame Consistency}
    & Background Consistency $\uparrow$~\cite{huang2024vbench}& Stability of background elements and details across all frames. & CLIP\\
    & & Human Identity Consistency $\uparrow$~\cite{Zheng2025VBench20AV}& Consistency of facial characteristics across all frames. & RetinaFace \& ArcFace\\
    & & Human Clothes Consistency $\uparrow$~\cite{Zheng2025VBench20AV}& Consistency of human attire and outfits across all frames. &  LLaVA-Video-7B-Qwen2\\

    \midrule

    % ==========================================
    % Domain 2: Audio Quality (5 Dimensions)
    % ==========================================
    \multirow{5}{*}{\rotatebox{90}{\begin{tabular}{@{}c@{}}\textbf{Audio} \\ \textbf{Quality}\end{tabular}}}
    & \multirow{3}{2.6cm}{Acoustic Perception} 
    & Stability $\uparrow$& Perceived acoustic consistency without unnatural harsh artifacts. & Resemblyzer \& Librosa\\
    & & Purity $\uparrow$& Auditory cleanliness, free from grainy noise or perceived impurities. & RoFormer \\
    & & Acoustic Fullness $\uparrow$ &  Perceived auditory richness with a robust and non-hollow sound. & Gemini-2.5-Pro \\
    \cmidrule{2-5}
    & \multirow{2}{3.5cm}{Cognitive Perception}
     & Naturalness $\uparrow$ ~\cite{hua2025vabench} & Resemblance of the generated speech to authentic human voice. &  NISQA \\
    & & Speech Clarity $\uparrow$ ~\cite{hua2025vabench} & Human-perceived clarity of the speech signal. & DNSMOS \\

    \midrule

    % ==========================================
    % Domain 3: Audio-Video Coherence (11 Dimensions)
    % ==========================================
    \multirow{11}{*}{\rotatebox{90}{\begin{tabular}{@{}c@{}}\textbf{Audio-Video} \\ \textbf{Consistency}\end{tabular}}} 
    & \multirow{4}{3.5cm}{Semantic Consistency} 
    & Subject Consistency $\uparrow$& Stability of visual subject and corresponding audio voiceprint. & DINO \& ECAPA-TDNN \\
    & & Action Consistency $\uparrow$& Verification that visual actions match the acoustic events. &  Gemini-2.5-Pro\\
    & & Scene Consistency $\uparrow$& Match between visual environment and acoustic background. &  Gemini-2.5-Pro\\
    & & Causality Consistency $\uparrow$& Logical cause-and-effect sequence between actions and sounds. & Gemini-2.5-Pro \\
    \cmidrule{2-5}
    & \multirow{3}{3.5cm}{Perception Consistency}
    & Scale Consistency $\uparrow$& Object physical size corresponds to the acoustic scale. &  Gemini-2.5-Pro\\
    & & Spatial Consistency $\uparrow$& Audio volume dynamically adjusts to the visual source distance. & YOLO \\
    & & Atmosphere Consistency $\uparrow$& Alignment of the visual mood with the acoustic vibe. &  Gemini-2.5-Pro\\
    \cmidrule{2-5}
    & \multirow{3}{3.5cm}{Temporal Consistency}
    & Lip Synchronization $\uparrow$ & Coordination between mouth movements and spoken phonemes. & LSE-D  \\
    && Time Synchronization $\uparrow$& Temporal alignment between visual events and audio. & Synchformer  \\
    & & Multi-Shot Consistency $\uparrow$& Stability of visual and acoustic profiles across consecutive scenes. &  ViCLIP \& CLAP \& ECAPA-TDNN \\
    \cmidrule{2-5}
    & Audio-Video Plausibility 
    & Audio-Video Plausibility $\uparrow$& Plausibility of the generated sound within the given visual context. & ImageBind \\
    \midrule

    % ==========================================
    % Domain 4: Condition Consistency (6 Dimensions)
    % ==========================================
    % 【核心修改】在这里嵌套了一个迷你的 tabular，将单词强制分作两行后再旋转
    \multirow{4}{*}{\rotatebox{90}{\begin{tabular}{@{}c@{}}\textbf{Condition} \\ \textbf{Consistency}\end{tabular}}} 
    & \multirow{4}{2.6cm}{Text Consistency} 
    & Text-Video Consistency $\uparrow$& Accuracy of the visual content in reflecting the textual descriptions. &  ViCLIP \\
    & & Text-Audio Consistency $\uparrow$& Alignment of the acoustic semantics with textual prompts. &  CLAP\\
    & & Text-AV Consistency $\uparrow$& Alignment of visual and audio onset/offset with temporal prompts. &  ViCLIP \& CLAP \& ImageBind \& IOU\\    
    && Text-Video Style Consistency $\uparrow$~\cite{huang2024vbench}& Consistency of the overall visual style with the textually specified style. &  CLIP\\
    % \cmidrule{2-5}
    % & \multirow{1}{2.6cm}{Image Consistency}
    % & Image-Video Consistency $\uparrow$& Preservation of the reference image structure in the generated video. &  \\

    \bottomrule
  \end{tabular}}
\caption{Overview of the Proposed Hierarchical Evaluation Framework.}
 
  \label{tab:1}
\end{table*}

Despite their different designs, existing methods often rely on broad proxy measures for audio-video alignment. For example, VABench~\cite{hua2025vabench} and T2AV-Compass~\cite{cao2025t2avcompass} primarily use ImageBind~\cite{girdhar2023imagebind} for cross-modal semantic similarity and Synchformer ~\cite{Iashin2024SynchformerES} for temporal synchronization. While useful, these metrics capture only limited aspects of the multifaceted relationships between audio and video, leaving distinct sources of inconsistency entangled. A more diagnostic evaluation requires decomposing audio-video consistency into semantic consistency, perception consistency, temporal consistency, and audio-video plausibility, each of which can be further divided into explicit capability dimensions. HAVE formalizes this hierarchy and evaluates each capability separately, enabling more precise and interpretable diagnosis. Moreover, rather than applying a fixed metric suite, HAVE uses a sample-adaptive agent to select relevant dimensions and evaluators, reducing manual effort and computational cost.

\section{HAVE}

\subsection{Framework Overview}

As shown in Fig.~\ref{fig:1}, HAVE provides an end-to-end framework for fine-grained T2AV diagnosis. It defines 25 hierarchical dimensions and uses them to construct an open-domain benchmark with text and text-image conditions. Expert dimension-level annotations are used to calibrate evaluators developed or adapted in HAVE toward human judgment. During evaluation, HAVE either follows annotated dimension mappings or uses an agent to analyze the condition and generated content, select applicable dimensions, and invoke their evaluators. Final scores are compiled to yield an analysis report that reveals model strengths and weaknesses for targeted refinement.

\subsection{Hierarchical Evaluation Framework}

HAVE organizes T2AV evaluation into a hierarchical taxonomy for fine-grained diagnosis. As summarized in Tab.~\ref{tab:1}, it covers four domains: video quality, audio quality, audio-video consistency, and condition consistency, which are further divided into intermediate categories and 25 measurable dimensions. Each dimension is defined by a specific criterion and paired with a dedicated evaluator.

{\bf Video Quality.} This domain evaluates visual fidelity independently of audio, covering intra-frame quality and inter-frame consistency. Since video evaluation is well established, we adopt relevant metrics from VBench~\cite{huang2024vbench} and VBench2.0~\cite{Zheng2025VBench20AV}.

For intra-frame quality, we use: (1) {\it Image Quality}, which measures low-level fidelity, including sharpness, noise, and color contrast; and (2) {\it Aesthetic Quality}, which evaluates visual appeal and composition. For inter-frame consistency, we assess: (1) {\it Background Consistency}, which measures scene stability; (2) {\it Human Identity Consistency}, which evaluates facial preservation; and (3) {\it Human Clothes Consistency}, which measures attire consistency across frames.

\textbf{Audio Quality.} This domain evaluates acoustic fidelity independently of the visual modality. We divide it into two categories: Acoustic Perception and Cognitive Perception.

Acoustic Perception captures low-level acoustic properties: (1) \textit{Stability} measures temporal consistency and penalizes unnatural fluctuations or harsh artifacts. We aggregate the temporal variance of speaker identity~\cite{Wan2017GeneralizedEL}, RMS energy, integrated loudness~\cite{Crockett2004ANO}, and spectral features. (2) \textit{Purity} measures background noise and acoustic artifacts. We use Mel-Band RoFormer~\cite{poiqazwsx_melband_roformer_denoise_ckpt} to separate the clean audio and compute the signal-to-noise ratio between the original signal and residual noise. (3) \textit{Acoustic Fullness} evaluates whether the audio sounds rich and balanced rather than hollow or thin. We employ a multimodal large model~\cite{gemini3pro2024} to assess frequency-band completeness and energy balance.

For Cognitive Perception, we adopt two metrics from VABench~\cite{hua2025vabench}: (1) \textit{Naturalness}, which measures whether generated speech sounds human-like rather than robotic or synthetic; and (2) \textit{Speech Clarity}, which evaluates speech intelligibility and whether linguistic content remains distinguishable from background noise. Both metrics are further validated through expert annotations.

\textbf{Audio-Video Consistency.} This domain evaluates interactions between the visual and acoustic streams through four subcategories: semantic consistency, perceptual consistency, temporal consistency, and audio-video plausibility.

Semantic Consistency (four dimensions): (1) \textit{Subject Consistency} jointly measures visual identity and voiceprint stability. We extract frame-level DINO features~\cite{Zhang2022DINODW} and segment-level ECAPA-TDNN speaker embeddings~\cite{Desplanques2020ECAPATDNNEC}, compare them with the initial and preceding anchors, and apply duration-weighted fusion. (2) \textit{Action Consistency} assesses whether visual actions match the semantic events in the audio. (3) \textit{Causality Consistency} evaluates whether actions and sounds follow a plausible cause--effect order by examining preconditions, event sequences, and state transitions. (4) \textit{Scene Consistency} compares acoustic scene cues with visual attributes such as location, weather, and lighting. The latter three dimensions are evaluated using an MLLM~\cite{gemini3pro2024}.

Perception Consistency (three dimensions): (1) \textit{Scale Consistency} uses an MLLM~\cite{gemini3pro2024} to judge whether object scale agrees with the perceived intensity and character of its sound. (2) \textit{Spatial Consistency} tests whether loudness varies with the visual distance of the sound source. We estimate relative distance from YOLO~\cite{Ge2021YOLOXEY} bounding-box size and compare its temporal trend with audio loudness. (3) \textit{Atmosphere Consistency} uses an MLLM~\cite{gemini3pro2024} to assess whether visual mood and lighting match acoustic ambience and reverberation.

Temporal Consistency (three dimensions): (1) \textit{Lip Synchronization} evaluates mouth-speech alignment by discarding LSE-C and augmenting LSE-D from SyncNet~\cite{chung2016out} with a temporal-offset penalty. (2) \textit{Time Synchronization} evaluates the temporal alignment of visual events and corresponding sounds using Synchformer~\cite{Iashin2024SynchformerES} and the correlation between temporal activity profiles derived from visual changes and audio energy. (3) \textit{Multi-Shot Consistency} measures cross-shot stability of subjects and event semantics. Adjacent-shot similarity is computed using ViCLIP~\cite{Wang2023InternVidAL}, CLAP~\cite{Wu2022LargeScaleCL}, and speaker embeddings. An AudioSet classifier~\cite{Gemmeke2017AudioSA} weights the audio features by sound type before duration-weighted fusion with visual similarity.

Audio-Video Plausibility measures whether a sound is contextually appropriate for the visual content. We locate high-energy audio regions and use ImageBind~\cite{girdhar2023imagebind} to compute audio-frame similarities.

\textbf{Condition Consistency.} This domain measures whether the generated content follows the input prompt across four dimensions. (1) \textit{Text-Video Consistency} evaluates prompt--video alignment. For multi-shot prompts, ViCLIP~\cite{Wang2023InternVidAL} averages the top-$k$ similarities between each shot description and segmented video clips, followed by averaging across shots. (2) \textit{Text-Audio Consistency} measures whether the generated audio matches the audio-related instructions. We use CLAP~\cite{Wu2022LargeScaleCL} to compute text--audio similarity over overlapping audio windows. (3) \textit{Text-AV Consistency} evaluates whether audio and visual events jointly follow prompt-specified semantics and temporal intervals. We combine the temporal IoU between generated event intervals and prompt-specified timestamps with text--video, text--audio, and audio--video similarities from ViCLIP~\cite{Wang2023InternVidAL}, CLAP~\cite{Wu2022LargeScaleCL}, and ImageBind~\cite{girdhar2023imagebind} into a duration-weighted score. (4) \textit{Text-Video Style Consistency}~\cite{huang2024vbench} assesses whether the generated video follows the visual style specified in the text.

% \begin{figure}[t]
%   \centering
%   \includegraphics[width=\linewidth]{fig/3.pdf}
%     \caption{Dimension distribution of the 80-prompt SRCC validation subset.}
%     \label{fig:2.4}
% \end{figure}

\begin{figure}[t]
  \centering
  \includegraphics[width=1\linewidth]{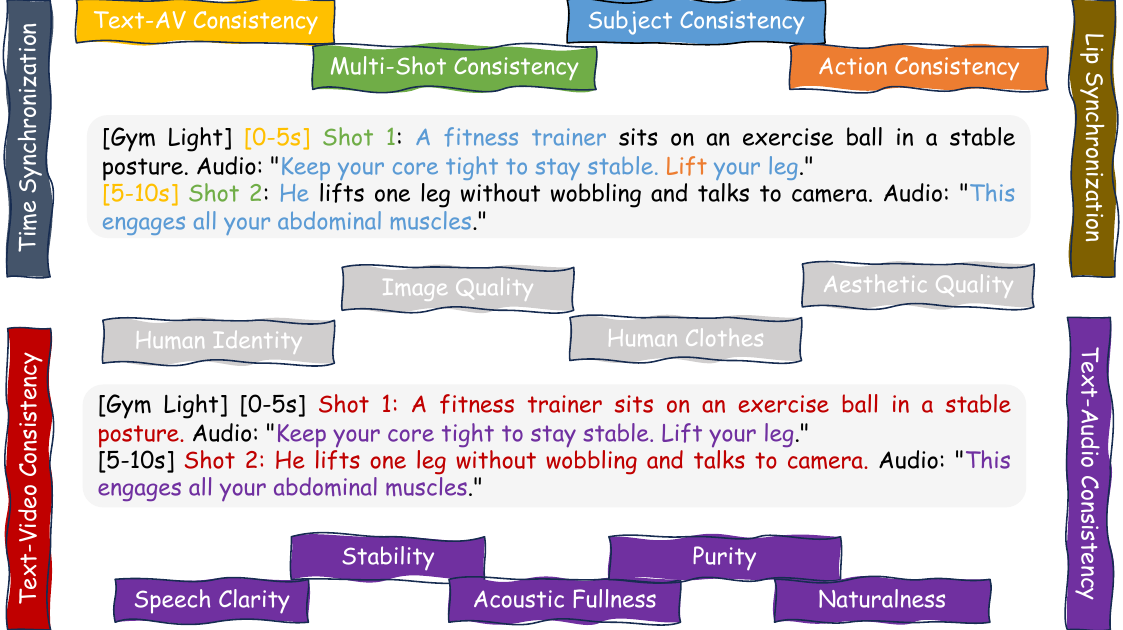}
\caption{Prompt design across dimensions.}
    \label{fig:2}
\end{figure}

\begin{figure}[t!]
  \centering
  \includegraphics[width=\linewidth]{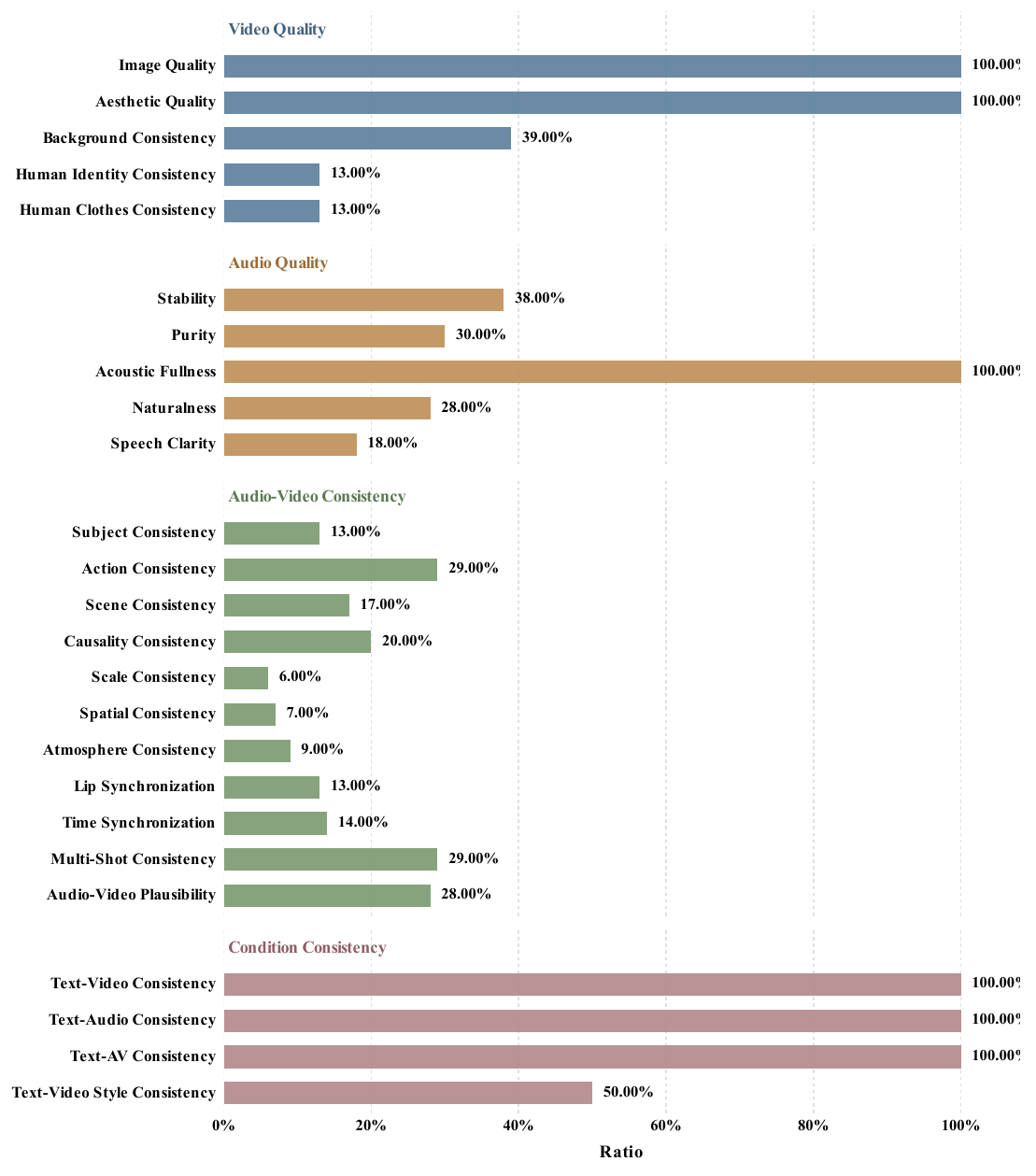}
\caption{Benchmark dimension distribution.}
    \label{fig:2.3}
\end{figure}

\subsection{Benchmark Construction}

Guided by the hierarchical taxonomy, we construct the benchmark prompts through a ``human-defined, model-assisted, and human-filtered'' pipeline. We first define attribute pools covering subjects, actions, scenes, styles, camera motions, lighting conditions, and audio elements. For each instance, human designers specify a compatible set of target dimensions and attributes, which Gemini~\cite{gemini3pro2024} then integrates into a coherent prompt. Each prompt thus covers multiple dimensions from the 25-dimension taxonomy while preserving semantic and narrative consistency. For example, a prompt may jointly specify multi-shot events, subject attributes, and corresponding audio events, as shown in Fig.~\ref{fig:2}. For text-image conditions, Nano Banana~\cite{google2025nanobanana} generates candidate images. All prompts and image conditions are manually reviewed to remove illogical, inconsistent, or low-quality cases, yielding 200 instances.

To ensure content diversity, the benchmark covers varied camera motions (e.g., fixed shots and panning), lighting conditions (e.g., natural sunlight and cyberpunk neon), audio elements (e.g., voiceovers and ambient sounds), and events ranging from daily activities to natural phenomena. Combining compatible capabilities per instance reflects realistic T2AV requests and supports multi-dimensional assessment per sample (see Fig.~\ref{fig:2.3} for the overall distribution).

\subsection{Expert Annotation}

To align and validate the developed or adapted evaluators with human judgment, we collect expert annotations for 140 prompts selected from the benchmark. These prompts cover diverse conditions and evaluation dimensions. Nine T2AV models, Sora 2~\cite{sora2_2025}, Veo 3~\cite{deepmind_veo3_2025}, Wan 2.6~\cite{tongyi_wan2_6_2025}, Kling 3~\cite{kling_2025}, Vidu~\cite{vidu3_2025}, Seedance 1.5~\cite{seedance1.5_2025}, Seedance 2~\cite{seedance2_2025}, LTX-2~\cite{HaCohen2026LTX2EJ}, and Ovi~\cite{Low2025OviTB}, generate one video per prompt, yielding videos with diverse quality levels and failure modes.

\begin{figure}[t]
  \centering
  \includegraphics[width=1\linewidth]{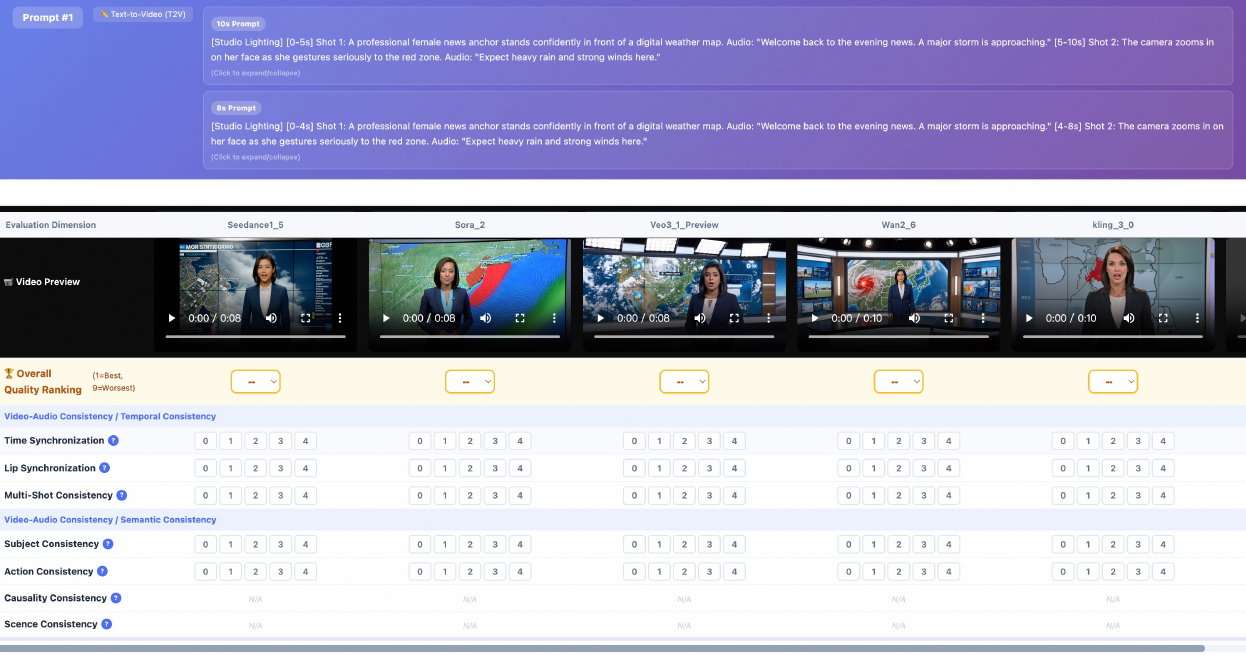}
\caption{Expert Annotation System.}
    \label{fig:3}
\end{figure}

Each video is independently rated by three experts along its applicable dimensions. Using the interface shown in Fig.~\ref{fig:3}, annotators assign scores on a five-level scale from 0 to 4, where 0 indicates complete failure and 4 indicates full satisfaction of the evaluated dimension.

The expert-annotated data are divided into two disjoint subsets at the prompt level. The first subset contains the videos generated by the nine T2AV models from 60 prompts, together with their dimension-level expert ratings. These annotations are used to calibrate the evaluator configurations. The second subset contains the videos generated from the remaining 80 prompts and their expert ratings. This subset is held out during calibration and is used only to evaluate evaluator--human agreement using Spearman's Rank Correlation Coefficient (SRCC) and pairwise ranking accuracy.

% The resulting annotations are partitioned into two subsets. One subset is used to calibrate evaluator configurations without updating model weights—specifically, by refining evaluator selection, processing logic, component weights, thresholds, and score normalization to improve agreement with human judgments. The remaining subset is utilized to calculate the Spearman's Rank Correlation Coefficient (SRCC) on the annotated data.

% We split the annotated data at the prompt level: 60 prompts are used to
% calibrate evaluator selection, processing logic, component weights,
% thresholds, and score normalization, while the remaining 80 form a
% held-out validation set for measuring evaluator--human agreement using
% SRCC and pairwise ranking accuracy.

%The remaining 140 prompts are reserved for final evaluation, preventing overlap between evaluator calibration and model assessment.

\subsection{Adaptive Evaluation Agent}

As shown in Fig.~\ref{fig:1}, we introduce a sample-adaptive agent that
selects and invokes applicable evaluators for each instance. The agent
operates in a zero-shot manner without fine-tuning, reward signals, or
in-context demonstrations. Given an input condition and its generated
audio-visual sample, it performs four steps: content recognition,
dimension selection, evaluator execution, and result aggregation.

In the recognition stage, Qwen3-Omni~\cite{xu2025qwen3} analyzes the generated audio-visual
content and produces a structured JSON output containing captions,
structural tags, and preliminary dimension estimates. In the selection
stage, a text-only Qwen3.5-Plus~\cite{qwen2026qwen35} model determines the applicable dimensions
by jointly considering the input condition, the recognition output, and
the definitions and strict applicability rules of all 25 dimensions.
The agent then invokes the evaluator associated with each selected
dimension to obtain dimension-level scores and supporting evidence.
These outputs are collected across all instances and aggregated into a
structured model report. Throughout the process, a ReAct-style validation
loop checks output validity, selection completeness, and evaluator
execution, automatically retrying failed steps when necessary.

\begin{table*}[t]
  \centering
  \small

  \label{tab:comprehensive_eval}
  \setlength{\tabcolsep}{5pt} % 稍微缩小列间距以容纳更多模型
  \renewcommand{\arraystretch}{1.2}
  \resizebox{1\textwidth}{!}{
  \begin{tabular}{@{} c l ccccccccccc @{}}
    \toprule
    % 使用 \multirow{2}{*} 让 Domain 和 Dimension 纵向跨越两行，实现垂直居中
    \multirow{2}{*}{\textbf{Domain}} & \multirow{2}{*}{\textbf{Dimension}} & \multicolumn{2}{c}{\textbf{Metric Validity}} & \multicolumn{9}{c}{\textbf{Model Performance}} \\
    \cmidrule(lr){3-4} \cmidrule(l){5-13}
    & & {\bf SRCC} & {\bf Pair-Wise Acc.} & \textbf{LTX-2} & \textbf{Ovi} & \textbf{Veo 3} & \textbf{Wan 2.6} & \textbf{Kling 3} & \textbf{Sora 2} & \textbf{Vidu 3} & \textbf{Seedance 1.5} & \textbf{Seedance 2} \\
    \midrule

    % ==========================================
    % Domain 1: Video Quality (保持原格式)
    % ==========================================
    \multirow{5}{*}{\rotatebox{90}{\begin{tabular}{@{}c@{}}\textbf{Video} \\ \textbf{Quality}\end{tabular}}} 
      & Image Quality $\uparrow$~\cite{huang2024vbench}& -- & -- & 0.6113 & 0.5830 & 0.6852 & {\bf 0.6994}  & 0.6374 & 0.6135 & 0.6683 & 0.6825 & 0.6608 \\
    & Aesthetic Quality $\uparrow$~\cite{huang2024vbench}& -- & --   & 0.5661 & 0.5408 & 0.6073 & 0.6089 & 0.5735 & 0.5650 & 0.5997 & {\bf 0.6097} & 0.5832 \\
    \cmidrule{2-13}
    & Background Consistency $\uparrow$~\cite{huang2024vbench}& -- & --   & 0.9296 & \textbf{0.9365} & 0.9251 & 0.9126 & 0.9313 & 0.9353 & 0.9256 & 0.9139 & 0.9083 \\
    & Human Identity $\uparrow$~\cite{Zheng2025VBench20AV}& -- & -- & 0.8284 & \textbf{0.9138} & 0.6748 & 0.7781 & 0.7375 & 0.8422 & 0.6595 & 0.8244 & 0.8492 \\
    & Human Clothes $\uparrow$~\cite{Zheng2025VBench20AV}& -- & -- & 0.8182 & 0.9167 & 0.8000 & 0.8182 & 0.9167 & \textbf{1.0000} & 0.9090 & \textbf{1.0000} & 0.9000 \\
    \midrule

    % ==========================================
    % Domain 2: Audio Quality (保持原格式)
    % ==========================================
    \multirow{5}{*}{\rotatebox{90}{\begin{tabular}{@{}c@{}}\textbf{Audio} \\ \textbf{Quality}\end{tabular}}} 
      & Stability $\uparrow$ & 0.7143 & 0.8095 & 0.6109 & 0.6704 & \textbf{0.7258} & 0.5554 & 0.6339 & 0.7162 & 0.5463 & 0.6624 & 0.6182 \\
    & Purity $\uparrow$& 0.6818   & 0.7895 & \textbf{0.7619} & 0.6105 & 0.3793 & 0.3699 & 0.3520 & 0.3631 & 0.3890 & 0.3644 & 0.4546 \\

    & Acoustic Fullness $\uparrow$& 0.7358 & 0.7062 & 0.7650 & 0.6600 & 0.8350 & 0.8800 & 0.8750 & 0.8150 & 0.8850 & 0.9050 & \textbf{0.9100} \\
    \cmidrule{2-13}
    & Naturalness $\uparrow$~\cite{hua2025vabench}             & 0.6732   & 0.8235 & 0.3049 & 0.3929 & 0.3386 & 0.3958 & 0.3571 & 0.2746 & 0.3674 & 0.4119 & \textbf{0.4224} \\
    & Speech Clarity $\uparrow$~\cite{hua2025vabench}          & 0.8108 & 0.8500 & 0.4534 & 0.5355 & 0.3718 & \textbf{0.5560} & 0.4043 & 0.3717 & 0.4867 & 0.5152 & 0.4614 \\

    \midrule

    % ==========================================
    % Domain 3: Audio-Video Consistency (保持原格式)
    % ==========================================
    \multirow{11}{*}{\rotatebox{90}{\begin{tabular}{@{}c@{}}\textbf{Audio-Video} \\ \textbf{Consistency}\end{tabular}}} 
      & Subject Consistency $\uparrow$& 0.7292 & 0.7300 & 0.7538 & \textbf{0.9379} & 0.8997 & 0.8971 & 0.8979 & 0.9152 & 0.8901 & 0.9127 & 0.8760 \\
    & Action Consistency $\uparrow$& 0.6843 & 0.7143 & 0.5158 & 0.5229 & 0.9159 & 0.8864 & 0.8900 & 0.8629 & 0.9118 & 0.9235 & \textbf{0.9494} \\
    & Scene Consistency $\uparrow$& 0.8164 & 0.8250 & 0.8522 & 0.9043 & 0.9130 & 0.9391 & 0.9391 & 0.9478 & \textbf{0.9565} & 0.9478 & 0.9478 \\
    & Causality Consistency $\uparrow$& 0.8191   & 0.7658 & 0.7724 & 0.5793 & 0.8897 & 0.8069 & 0.8966 & 0.8414 & 0.8759 & 0.8276 & \textbf{0.9103} \\
    \cmidrule{2-13}
    & Scale Consistency $\uparrow$& 0.9101 & 0.9119 & 0.4880 & 0.6720 & \textbf{0.9200} & 0.8240 & 0.6000 & 0.7600 & 0.8720 & 0.6800 & 0.8160 \\
    & Spatial Consistency $\uparrow$& 0.6279 & 0.6785 & 0.4940 & 0.5450 & 0.5113 & 0.5304 & 0.4709 & 0.5390 & 0.4844 & 0.5425 & \textbf{0.5992} \\
    & Atmosphere Consistency $\uparrow$& 0.8213 & 0.8645 & 0.8562 & 0.7485 & 0.9346 & 0.8931 & 0.8915 & 0.8831 & 0.9100 & 0.9115 & \textbf{0.9408} \\
    \cmidrule{2-13}
    & Lip Synchronization $\uparrow$ & 0.5001   & 0.6670 & 0.2135 & 0.2906 & 0.5272 & \textbf{0.6682} & 0.5249 & 0.4000 & 0.5953 & 0.6517 & 0.4417 \\
    & Time Synchronization $\uparrow$& 0.7190 & 0.7650 & 0.3998 & 0.3688 & 0.5126 & 0.3054 & \textbf{0.5484} & 0.3489 & 0.4956 & 0.5103 & 0.3695 \\
    & Multi-Shot Consistency $\uparrow$& 0.7034 & 0.7490 & 0.8364 & 0.8348 & 0.7866 & 0.8166 & \textbf{0.9002} & 0.7337 & 0.7580 & 0.7967 & 0.7475 \\
    \cmidrule{2-13}
    & Audio-Video Plausibility $\uparrow$& 0.6973 & 0.7249 & 0.4249 & 0.4169 & \textbf{0.6063} & 0.3807 & 0.3880 & 0.4270 & 0.5021 & 0.5355 & 0.5753 \\
    \midrule

    % ==========================================
    % Domain 4: Condition Consistency (保持原格式)
    % ==========================================
    \multirow{4}{*}{\rotatebox{90}{\begin{tabular}{@{}c@{}}\textbf{Condition} \\ \textbf{Consistency}\end{tabular}}} 
      & Text-Video Consistency $\uparrow$& 0.6820 & 0.6740 & 0.5831 & 0.5852 & 0.5968 & 0.5815 & 0.5920 & \textbf{0.6322} & 0.5943 & 0.5670 & 0.5895 \\
    & Text-Audio Consistency $\uparrow$& 0.6760   & 0.7350 & 0.4805 & 0.3725 & 0.5350 & 0.4293 & 0.5295 & 0.4465 & \textbf{0.6017} & 0.5305 & 0.4647 \\
    & Text-AV Consistency $\uparrow$& 0.8450 & 0.8890 & 0.2979 & 0.2976 & 0.5939 & 0.2991 & 0.5782 & \textbf{0.7852} & 0.4734 & 0.3856 & 0.6488 \\
    & Text-Video Style Consistency $\uparrow$~\cite{huang2024vbench}& -- & --   & 0.2423  & 0.2330 & \textbf{0.2456} & 0.2398  & 0.2419 & 0.2381 & 0.2399 & 0.2335 & 0.2390 \\
    \bottomrule

  \end{tabular}}
    \caption{Evaluating SOTA T2AV models across 25 fine-grained dimensions. ``--'' denotes metrics adopted without revalidation.}
  \label{tab:2}
\end{table*}

\section{Experiments}

\subsection{Implementation}

We evaluate nine T2AV generation models, including seven closed-source models, Sora 2~\cite{sora2_2025}, Veo 3~\cite{deepmind_veo3_2025}, Wan 2.6~\cite{tongyi_wan2_6_2025}, Kling 3~\cite{kling_2025}, Vidu~\cite{vidu3_2025}, Seedance 1.5~\cite{seedance1.5_2025}, and Seedance 2~\cite{seedance2_2025}, and two open-source models, LTX-2~\cite{HaCohen2026LTX2EJ} and Ovi~\cite{Low2025OviTB}. All models use their default generation settings. To accommodate different output durations, we adapt prompt timestamps to each model while preserving the number of shots and their relative temporal proportions, ensuring consistent semantic and structural content. Image conditions are provided at a default resolution of $800\times600$ and resized only when required by a model's input constraints.

% \begin{figure}[!t]
%     \centering
%     \includegraphics[width=1.15\linewidth]{fig/5.pdf}
%     \caption{Radar-chart comparison of representative T2AV models across the 25 evaluation dimensions. The chart provides a holistic view of each model's capability profile and highlights its relative strengths and weaknesses.}
%     \label{fig:5}
% \end{figure}

\subsection{Text-to-Audio-Visual Generation}

After calibrating the evaluator configurations on the 60-prompt alignment subset, we freeze all evaluator choices, processing rules, component weights, thresholds, and score-normalization procedures. We then evaluate the nine T2AV generation models on the remaining 140 prompts, which are excluded from evaluator calibration. The scores reported in Tab.~\ref{tab:2} are computed only on this 140-prompt evaluation set. The fine-grained performance of the nine models across 25 dimensions is presented in Tab.~\ref{tab:2}. 

For \textit{Video Quality}, Wan 2.6 achieves the best image quality, Seedance 1.5 leads in aesthetics, and Ovi performs best in background and identity consistency. Sora 2 and Seedance 1.5 jointly achieve the highest clothing consistency. 

For \textit{Audio Quality}, Veo 3 leads in stability, LTX-2 achieves the best purity, Seedance 2 performs best in acoustic fullness and naturalness, and Wan 2.6 leads in speech clarity.

Performance is more fragmented for \textit{Audio-Video Consistency}. Seedance 2 leads in action, causality, spatial, and atmosphere consistency; Kling 3 performs best in time synchronization and multi-shot consistency; and Wan 2.6 achieves the strongest lip synchronization. Ovi, Vidu, and Veo 3 respectively lead in subject consistency, scene consistency, and both scale consistency and audio-video plausibility.

For \textit{Condition Consistency}, Sora 2 achieves the highest text-video and text-AV alignment, while Vidu and Veo 3 lead in text-audio and text-video style consistency, respectively. 

Overall, no model dominates all four domains. Seedance 2 ranks first in six fine-grained dimensions, the largest number among the evaluated models, whereas the remaining models exhibit complementary strengths.

\subsection{Expert Calibration and Validation}

\begin{figure}[t]
  \centering
  \includegraphics[width=\linewidth]{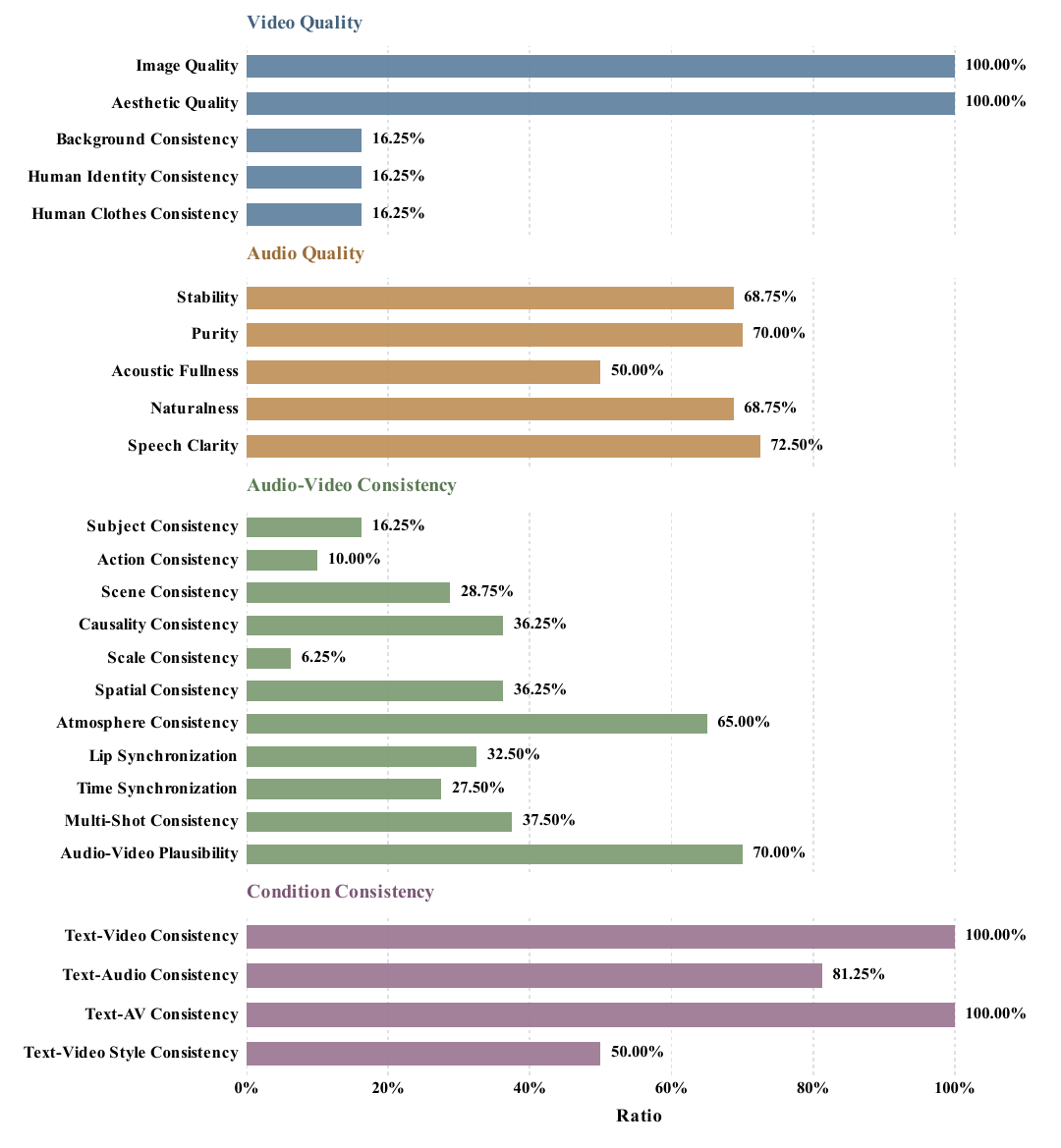}
\caption{SRCC validation set distribution.}
    \label{fig:2.4}
\end{figure}

As described above, the annotated data are split at the prompt level into 60 calibration prompts and 80 held-out validation prompts, whose dimension distribution is shown in Fig.~\ref{fig:2.4}.

{\bf Calibration.} Published metrics are adopted without modification and are not involved in the calibration process. Calibration is performed only for the configurable or composite evaluators introduced in our method. Specifically, we use expert ratings from the 60-prompt calibration subset to calibrate only the configurable or composite evaluators without updating the weights of their underlying models. The calibration strategy depends on the evaluator type. For model-based evaluators, we select the most suitable backbone and refine feature-processing procedures, visual--audio fusion weights, similarity functions, decision thresholds, and score aggregation. For MLLM-based evaluators, we refine the zero-shot evaluation prompts by incorporating explicit dimension definitions, applicability conditions, reasoning constraints, and scoring criteria to better reflect expert judgments. Final configurations are selected based on their agreement with human ratings, measured by SRCC and pairwise ranking accuracy.

{\bf Validation.} After calibration, the evaluator configurations are frozen and applied to the 80-prompt held-out validation subset. For each dimension included in the human-agreement validation, automated scores are compared with the averaged expert ratings over all applicable validation samples.

Since multiple samples may receive identical scores, tied values are
assigned their average ranks. SRCC is computed as the Pearson correlation
between the ranks of automated scores and human ratings:
\begin{equation}
\rho_s =
\frac{
\sum_{i=1}^{n}(R_i-\bar{R})(S_i-\bar{S})
}{
\sqrt{\sum_{i=1}^{n}(R_i-\bar{R})^2}
\sqrt{\sum_{i=1}^{n}(S_i-\bar{S})^2}
},
\end{equation}
where $R_i$ and $S_i$ denote the ranks of the automated score and the
averaged expert rating for the $i$-th sample, respectively, and $n$ is
the number of applicable samples for that dimension.

Pairwise ranking accuracy measures whether the evaluator and experts
agree on the relative quality of two model outputs generated from the
same prompt.

\begin{table}[t]
  \centering
  \resizebox{\columnwidth}{!}{
    \begin{tabular}{lccccc}
      \toprule
      Method & Precision & Recall & F1 Score
      & Time (s/sample) & Cost (\$/sample) \\
      \midrule
      Adaptive Agent  & 0.778 & 0.932 & 0.848 & $\sim$ 22  & 0.017 \\
      Human Annotation & --    & --    & --    & $\sim$ 600 & 0.88  \\
      \bottomrule
    \end{tabular}
  }
    \caption{Dimension-selection performance and efficiency of the
  adaptive agent. Human annotations serve as ground truth.}
  \label{tab:agent_efficiency}
\end{table}

The validation results demonstrate strong agreement between the proposed evaluators and expert judgments. Under the same evaluation protocol, most achieve an SRCC above $0.6$, matching or surpassing established metrics such as Naturalness and Speech Clarity. Beyond this direct comparison, results reported in the broader AIGC evaluation literature provide further context for interpreting this level of correlation. In this field, an SRCC around $0.6$ is generally considered competitive, as widely used metrics report comparable agreement with human judgments, including TIFA~\cite{Hu2023TIFAAA} ($0.493$--$0.597$), CLIPScore~\cite{hessel2021clipscore} ($0.59$--$0.74$), and Patch-VQ~\cite{ying2021patch} ($0.651$--$0.827$). In this context, excluding Lip Synchronization, our proposed evaluators achieve SRCCs ranging from $0.6279$ to $0.9101$ and pairwise ranking accuracies from $0.6740$ to $0.9119$ on the held-out validation set. 

For Lip Synchronization, the lower SRCC reflects the capability gap between human contextual reasoning and SyncNet~\cite{chung2016out} rather than a flaw in our metric design. Specifically, our adapted evaluator reaches an SRCC of $0.5001$, improving upon vanilla SyncNet~\cite{chung2016out} with an SRCC of $0.4750$. However, this correlation remains relatively low because human experts can leverage broader contextual cues to accurately judge lip synchronization under partial occlusion, head rotation, or weak visual signals, whereas SyncNet~\cite{chung2016out} is sensitive to such conditions. Even so, our evaluator still achieves a pairwise ranking accuracy of $0.6670$, demonstrating solid discriminative capability. 

Overall, these results support the reliability of our evaluators for fine-grained T2AV assessment; moreover, as underlying specialist and backbone evaluation models continue to advance, their seamless integration into our modular framework will further improve recognition and evaluation accuracy, making HAVE increasingly comprehensive.

\subsection{Agent Effectiveness and Efficiency}

To assess whether the agent can reliably automate dimension selection, we compare its predictions with human annotations. We formulate dimension selection as a multi-label classification task. Given the input condition and generated audio-visual content, the agent selects applicable dimensions, evaluated by precision, recall, and F1 score. We also compare the agent with manual annotation in processing time and cost per instance. In Tab.~\ref{tab:agent_efficiency}, it achieves a recall of $0.932$ and an F1 score of $0.848$, covering most applicable dimensions with reasonable precision. Its precision of $0.778$ indicates occasional over-selection, consistent with our goal of prioritizing coverage and avoiding missed capabilities. The agent also substantially reduces annotation time and cost, enabling scalable T2AV evaluation.

\section{Conclusion}

We proposed HAVE, a hierarchical and fine-grained evaluation framework that systematically decomposes text-to-audio-visual (T2AV) generation capabilities into explicit and measurable dimensions. HAVE organizes evaluation into 25 dimensions across video quality, audio quality, audio-video consistency, and condition consistency, with a dedicated evaluator for each dimension. Expert annotations calibrate configurable evaluators and validate their agreement with human judgment, while a sample-adaptive agent selects relevant dimensions and invokes the corresponding evaluators for each instance. Using HAVE, we evaluated nine representative open- and closed-source T2AV models and found that current systems exhibit complementary strengths, with no single model consistently dominating all four domains. These results demonstrate the value of capability-level evaluation for identifying specific failure modes and provide a practical foundation for developing more coherent, controllable, and perceptually convincing T2AV generation systems.

\section*{Acknowledgments}
% TODO: Fill in acknowledgments or remove this section if not needed.
We gratefully acknowledge the financial support from the National Key Research and Development Program of China (Grant Nos.~2024YFF0907802 and 2024YFF0907803).

\bibliography{aaai2027}

\begin{thebibliography}{47}
\providecommand{\natexlab}[1]{#1}

\bibitem[{Bain et~al.(2023)Bain, Huh, Han, and Zisserman}]{Bain2023WhisperXTS}
Bain, M.; Huh, J.; Han, T.; and Zisserman, A. 2023.
\newblock WhisperX: Time-Accurate Speech Transcription of Long-Form Audio.
\newblock In \emph{Interspeech}.

\bibitem[{Blattmann et~al.(2023)Blattmann, Dockhorn, Kulal, Mendelevitch,
  Kilian, Lorenz, Levi, English, Voleti, Letts et~al.}]{blattmann2023stable}
Blattmann, A.; Dockhorn, T.; Kulal, S.; Mendelevitch, D.; Kilian, M.; Lorenz,
  D.; Levi, Y.; English, Z.; Voleti, V.; Letts, A.; et~al. 2023.
\newblock Stable video diffusion: Scaling latent video diffusion models to
  large datasets.
\newblock \emph{arXiv preprint arXiv:2311.15127}.

\bibitem[{{ByteDance}(2025)}]{seedance1.5_2025}
{ByteDance}. 2025.
\newblock Seedance 1.5: Video generation model.

\bibitem[{{ByteDance}(2026)}]{seedance2_2025}
{ByteDance}. 2026.
\newblock Seedance 2: Video generation model.

\bibitem[{Cao et~al.(2025)Cao, Wang, Wang, Wang, Zhang, Chen, Deng, Wang, Guo,
  Liao, Zhang, Zhang, and Liu}]{cao2025t2avcompass}
Cao, Z.; Wang, T.; Wang, J.; Wang, Y.; Zhang, Y.; Chen, J.; Deng, M.; Wang, J.;
  Guo, Y.; Liao, C.; Zhang, Y.; Zhang, Z.; and Liu, J. 2025.
\newblock T2AV-Compass: Towards Unified Evaluation for Text-to-Audio-Video
  Generation.
\newblock \emph{arXiv preprint arXiv:2512.21094}.

\bibitem[{Chen et~al.(2022)Chen, Du, Zhu, Ma, Berg-Kirkpatrick, and
  Dubnov}]{Chen2022HTSATAH}
Chen, K.; Du, X.; Zhu, B.; Ma, Z.; Berg-Kirkpatrick, T.; and Dubnov, S. 2022.
\newblock HTS-AT: A Hierarchical Token-Semantic Audio Transformer for Sound
  Classification and Detection.
\newblock \emph{ICASSP 2022 - 2022 IEEE International Conference on Acoustics,
  Speech and Signal Processing (ICASSP)}, 646--650.

\bibitem[{Chung and Zisserman(2016)}]{chung2016out}
Chung, J.~S.; and Zisserman, A. 2016.
\newblock Out of time: automated lip sync in the wild.
\newblock In \emph{Asian conference on computer vision}, 251--263. Springer.

\bibitem[{Crockett, Seefeldt, and Smithers(2004)}]{Crockett2004ANO}
Crockett, B.~G.; Seefeldt, A.~J.; and Smithers, M. 2004.
\newblock A New Objective Measure of Perceived Loudness.
\newblock \emph{Journal of The Audio Engineering Society}.

\bibitem[{Cui et~al.(2026)Cui, Liu, Fang, Xu, Liu, Xu, Pian, Deng, Du, Ge, and
  Tian}]{Cui2026DoJA}
Cui, Z.; Liu, X.; Fang, H.; Xu, M.; Liu, J.; Xu, Z.; Pian, W.; Deng, S.; Du,
  F.; Ge, C.; and Tian, Y. 2026.
\newblock Do Joint Audio-Video Generation Models Understand Physics?
\newblock \emph{ArXiv}, abs/2605.07061.

\bibitem[{Desplanques, Thienpondt, and
  Demuynck(2020)}]{Desplanques2020ECAPATDNNEC}
Desplanques, B.; Thienpondt, J.; and Demuynck, K. 2020.
\newblock ECAPA-TDNN: Emphasized Channel Attention, Propagation and Aggregation
  in TDNN Based Speaker Verification.
\newblock In \emph{Interspeech}.

\bibitem[{Ge et~al.(2021)Ge, Liu, Wang, Li, and Sun}]{Ge2021YOLOXEY}
Ge, Z.; Liu, S.; Wang, F.; Li, Z.; and Sun, J. 2021.
\newblock YOLOX: Exceeding YOLO Series in 2021.
\newblock \emph{ArXiv}, abs/2107.08430.

\bibitem[{Gemmeke et~al.(2017)Gemmeke, Ellis, Freedman, Jansen, Lawrence,
  Moore, Plakal, and Ritter}]{Gemmeke2017AudioSA}
Gemmeke, J.~F.; Ellis, D. P.~W.; Freedman, D.; Jansen, A.; Lawrence, W.; Moore,
  R.~C.; Plakal, M.; and Ritter, M. 2017.
\newblock Audio Set: An ontology and human-labeled dataset for audio events.
\newblock \emph{2017 IEEE International Conference on Acoustics, Speech and
  Signal Processing (ICASSP)}, 776--780.

\bibitem[{Girdhar et~al.(2023)Girdhar, El-Nouby, Liu, Singh, Alwala, Joulin,
  and Misra}]{girdhar2023imagebind}
Girdhar, R.; El-Nouby, A.; Liu, Z.; Singh, M.; Alwala, K.~V.; Joulin, A.; and
  Misra, I. 2023.
\newblock Imagebind: One embedding space to bind them all.
\newblock In \emph{Proceedings of the IEEE/CVF conference on computer vision
  and pattern recognition}, 15180--15190.

\bibitem[{Google(2025)}]{gemini3pro2024}
Google. 2025.
\newblock Gemini 2.5 Pro.
\newblock \url{https://gemini.google.com/}.
\newblock Large Language Model.

\bibitem[{{Google DeepMind}(2025)}]{google2025nanobanana}
{Google DeepMind}. 2025.
\newblock Gemini 2.5 Flash Image (Nano Banana).

\bibitem[{{Google DeepMind}(2026)}]{deepmind_veo3_2025}
{Google DeepMind}. 2026.
\newblock Veo 3: Video generation model.

\bibitem[{Guzhov et~al.(2021)Guzhov, Raue, Hees, and
  Dengel}]{Guzhov2021AudioclipEC}
Guzhov, A.; Raue, F.; Hees, J.; and Dengel, A.~R. 2021.
\newblock Audioclip: Extending Clip to Image, Text and Audio.
\newblock \emph{ICASSP 2022 - 2022 IEEE International Conference on Acoustics,
  Speech and Signal Processing (ICASSP)}, 976--980.

\bibitem[{HaCohen et~al.(2026)HaCohen, Brazowski, Chiprut, Bitterman, Kvochko,
  Berkowitz, Shalem, Lifschitz, Moshe, Porat, Richardson, Shiran, Chachy,
  Chetboun, Finkelson, Kupchick, Zabari, Guetta, Kotler, Bibi, Gordon, Panet,
  Benita, Armon, Kulikov, Inger, Shiftan, Melumian, and
  Farbman}]{HaCohen2026LTX2EJ}
HaCohen, Y.; Brazowski, B.; Chiprut, N.; Bitterman, Y.; Kvochko, A.; Berkowitz,
  A.; Shalem, D.; Lifschitz, D.; Moshe, D.; Porat, E.; Richardson, E.; Shiran,
  G.; Chachy, I.; Chetboun, J.; Finkelson, M.; Kupchick, M.; Zabari, N.;
  Guetta, N.~B.; Kotler, N.; Bibi, O.; Gordon, O.; Panet, P.; Benita, R.;
  Armon, S.; Kulikov, V.~M.; Inger, Y.; Shiftan, Y.; Melumian, Z.; and Farbman,
  Z. 2026.
\newblock LTX-2: Efficient Joint Audio-Visual Foundation Model.
\newblock \emph{ArXiv}, abs/2601.03233.

\bibitem[{Hershey et~al.(2016)Hershey, Chaudhuri, Ellis, Gemmeke, Jansen,
  Moore, Plakal, Platt, Saurous, Seybold, Slaney, Weiss, and
  Wilson}]{Hershey2016CNNAF}
Hershey, S.; Chaudhuri, S.; Ellis, D. P.~W.; Gemmeke, J.~F.; Jansen, A.; Moore,
  R.~C.; Plakal, M.; Platt, D.; Saurous, R.~A.; Seybold, B.; Slaney, M.; Weiss,
  R.~J.; and Wilson, K.~W. 2016.
\newblock CNN architectures for large-scale audio classification.
\newblock \emph{2017 IEEE International Conference on Acoustics, Speech and
  Signal Processing (ICASSP)}, 131--135.

\bibitem[{Hessel et~al.(2021)Hessel, Holtzman, Forbes, Le~Bras, and
  Choi}]{hessel2021clipscore}
Hessel, J.; Holtzman, A.; Forbes, M.; Le~Bras, R.; and Choi, Y. 2021.
\newblock Clipscore: A reference-free evaluation metric for image captioning.
\newblock In \emph{Proceedings of the 2021 conference on empirical methods in
  natural language processing}, 7514--7528.

\bibitem[{Hu et~al.(2023)Hu, Liu, Kasai, Wang, Ostendorf, Krishna, and
  Smith}]{Hu2023TIFAAA}
Hu, Y.; Liu, B.; Kasai, J.; Wang, Y.; Ostendorf, M.; Krishna, R.; and Smith,
  N.~A. 2023.
\newblock TIFA: Accurate and Interpretable Text-to-Image Faithfulness
  Evaluation with Question Answering.
\newblock \emph{2023 IEEE/CVF International Conference on Computer Vision
  (ICCV)}, 20349--20360.

\bibitem[{Hua et~al.(2026)Hua, Wang, Zeng, Huang, Liang, Niu, Chen, Xu, and
  Zhang}]{hua2025vabench}
Hua, D.; Wang, X.; Zeng, B.; Huang, X.; Liang, H.; Niu, J.; Chen, X.; Xu, Q.;
  and Zhang, W. 2026.
\newblock VABench: A Comprehensive Benchmark for Audio-Video Generation.
\newblock In \emph{Proceedings of the IEEE/CVF Conference on Computer Vision
  and Pattern Recognition (CVPR)}, 23345--23355.

\bibitem[{Huang et~al.(2024)Huang, He, Yu, Zhang, Si, Jiang, Zhang, Wu, Jin,
  Chanpaisit et~al.}]{huang2024vbench}
Huang, Z.; He, Y.; Yu, J.; Zhang, F.; Si, C.; Jiang, Y.; Zhang, Y.; Wu, T.;
  Jin, Q.; Chanpaisit, N.; et~al. 2024.
\newblock Vbench: Comprehensive benchmark suite for video generative models.
\newblock In \emph{Proceedings of the IEEE/CVF Conference on Computer Vision
  and Pattern Recognition}, 21807--21818.

\bibitem[{Iashin et~al.(2024)Iashin, Xie, Rahtu, and
  Zisserman}]{Iashin2024SynchformerES}
Iashin, V.~E.; Xie, W.; Rahtu, E.; and Zisserman, A. 2024.
\newblock Synchformer: Efficient Synchronization From Sparse Cues.
\newblock \emph{ICASSP 2024 - 2024 IEEE International Conference on Acoustics,
  Speech and Signal Processing (ICASSP)}, 5325--5329.

\bibitem[{Kong et~al.(2024)Kong, Tian, Zhang, Min, Dai, Zhou, Xiong, Li, Wu,
  Zhang et~al.}]{kong2024hunyuanvideo}
Kong, W.; Tian, Q.; Zhang, Z.; Min, R.; Dai, Z.; Zhou, J.; Xiong, J.; Li, X.;
  Wu, B.; Zhang, J.; et~al. 2024.
\newblock Hunyuanvideo: A systematic framework for large video generative
  models.
\newblock \emph{arXiv preprint arXiv:2412.03603}.

\bibitem[{{Kuaishou}(2026)}]{kling_2025}
{Kuaishou}. 2026.
\newblock Kling: Video generation model.

\bibitem[{Low, Wang, and Katyal(2025)}]{Low2025OviTB}
Low, C.; Wang, W.; and Katyal, C. 2025.
\newblock Ovi: Twin Backbone Cross-Modal Fusion for Audio-Video Generation.
\newblock \emph{ArXiv}, abs/2510.01284.

\bibitem[{{OpenAI}(2025)}]{sora2_2025}
{OpenAI}. 2025.
\newblock Sora 2: Video generation model.

\bibitem[{poiqazwsx(2024)}]{poiqazwsx_melband_roformer_denoise_ckpt}
poiqazwsx. 2024.
\newblock melband-roformer-denoise.

\bibitem[{{Qwen Team}(2026)}]{qwen2026qwen35}
{Qwen Team}. 2026.
\newblock Qwen3.5-397B-A17B.
\newblock ModelScope Model Card.
\newblock Qwen3.5-Plus is the hosted version; accessed July 18, 2026.

\bibitem[{{ShengShu Technology}(2026)}]{vidu3_2025}
{ShengShu Technology}. 2026.
\newblock Vidu 3: Video generation model.

\bibitem[{Soucek and Loko{\v{c}}(2020)}]{Soucek2020TransNetVA}
Soucek, T.; and Loko{\v{c}}, J. 2020.
\newblock TransNet V2: An Effective Deep Network Architecture for Fast Shot
  Transition Detection.
\newblock \emph{Proceedings of the 32nd ACM International Conference on
  Multimedia}.

\bibitem[{Su et~al.(2021)Su, Lu, Pan, Wen, and Liu}]{Su2021RoFormerET}
Su, J.; Lu, Y.; Pan, S.; Wen, B.; and Liu, Y. 2021.
\newblock RoFormer: Enhanced Transformer with Rotary Position Embedding.
\newblock \emph{ArXiv}, abs/2104.09864.

\bibitem[{{Tongyi Lab, Alibaba Cloud}(2025)}]{tongyi_wan2_6_2025}
{Tongyi Lab, Alibaba Cloud}. 2025.
\newblock Wan 2.6: Video generation model.

\bibitem[{Tzirakis et~al.(2017)Tzirakis, Trigeorgis, Nicolaou, Schuller, and
  Zafeiriou}]{Tzirakis2017EndtoEndME}
Tzirakis, P.; Trigeorgis, G.; Nicolaou, M.~A.; Schuller, B.; and Zafeiriou, S.
  2017.
\newblock End-to-End Multimodal Emotion Recognition Using Deep Neural Networks.
\newblock \emph{IEEE Journal of Selected Topics in Signal Processing}, 11:
  1301--1309.

\bibitem[{Wan et~al.(2017)Wan, Wang, Papir, and
  L{\'o}pez-Moreno}]{Wan2017GeneralizedEL}
Wan, L.; Wang, Q.; Papir, A.; and L{\'o}pez-Moreno, I. 2017.
\newblock Generalized End-to-End Loss for Speaker Verification.
\newblock \emph{2018 IEEE International Conference on Acoustics, Speech and
  Signal Processing (ICASSP)}, 4879--4883.

\bibitem[{Wang et~al.(2023)Wang, He, Li, Li, Yu, Ma, Chen, Wang, Luo, Liu,
  Wang, Wang, and Qiao}]{Wang2023InternVidAL}
Wang, Y.; He, Y.; Li, Y.; Li, K.; Yu, J.; Ma, X.~J.; Chen, X.; Wang, Y.; Luo,
  P.; Liu, Z.; Wang, Y.; Wang, L.; and Qiao, Y. 2023.
\newblock InternVid: A Large-scale Video-Text Dataset for Multimodal
  Understanding and Generation.
\newblock \emph{ArXiv}, abs/2307.06942.

\bibitem[{Wu et~al.(2022)Wu, Chen, Zhang, Hui, Berg-Kirkpatrick, and
  Dubnov}]{Wu2022LargeScaleCL}
Wu, Y.; Chen, K.; Zhang, T.; Hui, Y.; Berg-Kirkpatrick, T.; and Dubnov, S.
  2022.
\newblock Large-Scale Contrastive Language-Audio Pretraining with Feature
  Fusion and Keyword-to-Caption Augmentation.
\newblock \emph{ICASSP 2023 - 2023 IEEE International Conference on Acoustics,
  Speech and Signal Processing (ICASSP)}, 1--5.

\bibitem[{Xie et~al.(2025)Xie, Lei, Huang, Zhang, Jiang, Zhang, Ma, He, Zhang,
  He, Wang, Fang, Gao, Ablet, Zhang, Hu, Li, Lin, Feng, Yang, Rong, Wang, Shao,
  Zhao, Li, Yang, Wang, Yu, Yu, and Liu}]{xie2025phyavbench}
Xie, T.; Lei, W.; Huang, G.; Zhang, P.; Jiang, K.; Zhang, C.; Ma, F.; He, H.;
  Zhang, H.; He, J.; Wang, J.; Fang, L.; Gao, L.; Ablet, O.; Zhang, P.; Hu, R.;
  Li, S.; Lin, W.; Feng, X.; Yang, X.; Rong, Y.; Wang, Y.; Shao, Z.; Zhao, Z.;
  Li, C.; Yang, S.; Wang, W.; Yu, M.; Yu, D.; and Liu, L. 2025.
\newblock PhyAVBench: A Challenging Audio Physics-Sensitivity Benchmark for
  Physically Grounded Text-to-Audio-Video Generation.
\newblock \emph{arXiv preprint arXiv:2512.23994}.

\bibitem[{Xu et~al.(2025)Xu, Guo, Hu, Chu, Wang, He, Wang, Shi, He, Zhu
  et~al.}]{xu2025qwen3}
Xu, J.; Guo, Z.; Hu, H.; Chu, Y.; Wang, X.; He, J.; Wang, Y.; Shi, X.; He, T.;
  Zhu, X.; et~al. 2025.
\newblock Qwen3-omni technical report.
\newblock \emph{arXiv preprint arXiv:2509.17765}.

\bibitem[{Yang et~al.(2026)Yang, Zhang, Pan, Huang, Yang, Zhuo, Zhou, Zhou,
  Shan, Yang, Yang, You, and Zhao}]{Yang2026TMDBenchAM}
Yang, X.; Zhang, M.; Pan, C.; Huang, N.; Yang, Y.; Zhuo, F.; Zhou, P.; Zhou,
  J.; Shan, S.; Yang, S.; Yang, M.; You, Y.; and Zhao, Z. 2026.
\newblock TMD-Bench: A Multi-Level Evaluation Paradigm for Music-Dance
  Co-Generation.
\newblock \emph{ArXiv}, abs/2605.01809.

\bibitem[{Ying et~al.(2021)Ying, Mandal, Ghadiyaram, and Bovik}]{ying2021patch}
Ying, Z.; Mandal, M.; Ghadiyaram, D.; and Bovik, A. 2021.
\newblock Patch-vq:'patching up'the video quality problem.
\newblock In \emph{Proceedings of the IEEE/CVF conference on computer vision
  and pattern recognition}, 14019--14029.

\bibitem[{Zhang et~al.(2022)Zhang, Li, Liu, Zhang, Su, Zhu, shuan Ni, and yeung
  Shum}]{Zhang2022DINODW}
Zhang, H.; Li, F.; Liu, S.; Zhang, L.; Su, H.; Zhu, J.-J.; shuan Ni, L.~M.; and
  yeung Shum, H. 2022.
\newblock DINO: DETR with Improved DeNoising Anchor Boxes for End-to-End Object
  Detection.
\newblock \emph{ArXiv}, abs/2203.03605.

\bibitem[{Zhang et~al.(2021)Zhang, Sun, Jiang, Yu, Yuan, Luo, Liu, and
  Wang}]{Zhang2021ByteTrackMT}
Zhang, Y.; Sun, P.; Jiang, Y.; Yu, D.; Yuan, Z.; Luo, P.; Liu, W.; and Wang, X.
  2021.
\newblock ByteTrack: Multi-Object Tracking by Associating Every Detection Box.
\newblock \emph{ArXiv}, abs/2110.06864.

\bibitem[{Zheng et~al.(2025)Zheng, Huang, Liu, Zou, He, Zhang, Zhang, He,
  Zheng, Qiao, and Liu}]{Zheng2025VBench20AV}
Zheng, D.; Huang, Z.; Liu, H.; Zou, K.; He, Y.; Zhang, F.; Zhang, Y.; He, J.;
  Zheng, W.-S.; Qiao, Y.; and Liu, Z. 2025.
\newblock VBench-2.0: Advancing Video Generation Benchmark Suite for Intrinsic
  Faithfulness.
\newblock \emph{ArXiv}, abs/2503.21755.

\bibitem[{Zhou et~al.(2026{\natexlab{a}})Zhou, Li, Lin, Huang, Zhou, Yuan, Lan,
  Zhou, Li, Xu, Liao, Cheng, Chen, Mao, and Feng}]{zhou2026mtavgbench}
Zhou, Y.-H.; Li, H.; Lin, R.; Huang, H.; Zhou, J.; Yuan, C.; Lan, T.; Zhou, Z.;
  Li, Y.; Xu, J.; Liao, J.; Cheng, Y.-M.; Chen, X.; Mao, X.-L.; and Feng, Y.
  2026{\natexlab{a}}.
\newblock MTAVG-Bench: A Comprehensive Benchmark for Evaluating Multi-Talker
  Dialogue-Centric Audio-Video Generation.
\newblock \emph{arXiv preprint arXiv:2602.00607}.

\bibitem[{Zhou et~al.(2026{\natexlab{b}})Zhou, Lai, Wang, Yang, Xing, Yang,
  Dai, Qiu, and Luo}]{Zhou2026AVGenBenchAT}
Zhou, Z.; Lai, Z.; Wang, R.; Yang, Y.; Xing, Z.; Yang, Y.; Dai, Q.; Qiu, L.;
  and Luo, C. 2026{\natexlab{b}}.
\newblock AVGen-Bench: A Task-Driven Benchmark for Multi-Granular Evaluation of
  Text-to-Audio-Video Generation.
\newblock \emph{ArXiv}, abs/2604.08540.

\end{thebibliography}

\appendix
\setcounter{section}{0}
\setcounter{secnumdepth}{3}
\renewcommand{\thesection}{\Alph{section}}
\renewcommand{\thesubsection}{\thesection.\arabic{subsection}}
\renewcommand{\thesubsubsection}{\thesubsection.\arabic{subsubsection}}

\makeatletter
\renewcommand{\subsubsection}{%
  \@startsection{subsubsection}{3}{\z@}%
  {-6pt plus -2pt minus -1pt}%
  {-1em}%
  {\normalfont\normalsize\bfseries}%
}
\makeatother

\twocolumn[{%
  \vbox{%
    \hsize\textwidth
    \linewidth\hsize
    \vskip 0.625in minus 0.125in
    \centering
    {\LARGE\bfseries Supplementary Material \par}
    \vskip 2em
  }%
}]

\section{Dimension-Specific Evaluators}

\subsection{Audio Quality}

\subsubsection{Stability.}

To comprehensively evaluate the temporal stability of audio in generated videos, we propose a multi-dimensional audio stability metric based on complementary acoustic characteristics. Specifically, the metric analyzes audio fluctuations from four dimensions: speaker consistency, energy distribution, perceptual loudness, and spectral characteristics. Each dimension captures a different type of temporal artifact, such as speaker-identity shifts, abrupt amplitude changes, unnatural loudness variations, or discontinuities in spectral structure. The resulting sub-scores are mapped to a normalized range and aggregated into an overall audio stability score $S_{\mathrm{stability}} \in [0, 1] $. The specific calculation process is detailed as follows:

{\it Speaker Stability ($S_{spk}$):}
This evaluates whether the speaker characteristics remain consistent throughout the audio sequence. The audio is divided into overlapping short segments using a 1.0s window and a 0.5s step size. This window configuration is selected to balance the reliability of speaker feature extraction with the temporal resolution required to capture local timbre variations. Segments whose mean absolute amplitude is lower than 0.001 are regarded as inactive segments and discarded to avoid extracting unreliable embeddings from silent or near-silent regions.

For each remaining segment, a pre-trained Resemblyzer voice encoder~\cite{Wan2017GeneralizedEL}, based on the Generalized End-to-End speaker verification architecture, is employed to extract a 256-dimensional speaker embedding. The embedding of the first valid segment is selected as the anchor. Cosine similarities are subsequently calculated between each remaining valid segment and the anchor, excluding the self-similarity of the anchor. At least two valid segments are required to estimate cross-segment speaker consistency.

Let $s_{avg}$ denote the average similarity between the subsequent segments and the anchor, and let $s_{min}$ denote the minimum similarity. The speaker stability score is defined as:
\begin{equation}
S_{spk}
=
\operatorname{clip}
\left(
0.6s_{avg}+0.4s_{min},
0,1
\right).
\end{equation}

The average similarity reflects the overall consistency of speaker characteristics across the sequence, whereas the minimum similarity captures the most severe local deviation. Consequently, the inclusion of $s_{min}$ allows the metric to penalize abrupt timbre distortions or speaker-identity shifts that may otherwise be obscured by a high average similarity.

{\it Energy Stability ($S_{en}$):}
Energy stability measures the relative temporal variation of the audio amplitude. We first extract the frame-level Root Mean Square (RMS) energy sequence, which characterizes the short-term physical energy of the waveform. Since the absolute energy scale varies across samples, Min-Max normalization is applied independently to each audio sequence:
\begin{equation}
\hat{r}t
=
\frac{
r_t-\min{\tau}r_{\tau}
}{
\max_{\tau}r_{\tau}
-
\min_{\tau}r_{\tau}
+
\epsilon
},
\end{equation}
where $r_t$ denotes the RMS energy of the $t$-th frame and $\epsilon$ is a small constant introduced for numerical stability.

The standard deviation $\sigma_{rms}$ of the normalized RMS sequence is then calculated, and an exponential decay function is used to map the observed fluctuation to an energy stability score:
\begin{equation}
S_{en}
=
\exp(-3.0\sigma_{rms}).
\end{equation}

A smaller normalized standard deviation indicates that the RMS energy is distributed more uniformly over time, resulting in a score closer to 1. In contrast, a larger value indicates stronger relative energy fluctuations, such as abrupt amplitude bursts or unnatural alternations between high-energy and low-energy regions.

{\it Perceptual Loudness Stability ($S_{loud}$):}
Although RMS energy describes the physical amplitude of an audio signal, it does not fully reflect the frequency-dependent sensitivity of human hearing. We therefore introduce perceptual loudness stability to measure temporal variations that are more closely aligned with subjective listening perception.

The audio is divided using a 3.0 s sliding window with a 1.0 s step size. For each window, loudness is calculated using the ITU-R BS.1770 loudness measurement. Non-finite estimates produced by silent or near-silent windows are discarded. At least two valid loudness windows are required to compute reliable temporal statistics.

Let $\sigma_{lufs}$ denote the standard deviation of the valid loudness sequence, and let $R_{lufs}$ denote its range:
\begin{equation}
R_{lufs}
=
\max_t l_t-\min_t l_t,
\end{equation}
where $l_t$ is the loudness value of the $t$-th valid window. The perceptual loudness stability score is calculated as:
\begin{equation}
\begin{split}
S_{loud} 
&= 0.6\exp(-0.8\sigma_{lufs}) \\
&\quad + 0.4\exp \left( -0.3\max(0,R_{lufs}-3.0) \right).
\end{split}
\end{equation}

The first term measures the overall dispersion of perceptual loudness across the audio sequence. The second term penalizes excessive differences between the loudest and quietest windows. A tolerance margin of 3.0 LU is introduced so that moderate loudness variation within this range does not incur an additional range penalty, whereas larger variations progressively reduce the stability score. This design preserves natural loudness dynamics while remaining sensitive to severe and unnatural loudness fluctuations.

{\it Spectral Stability ($S_{spec}$):}
Spectral stability evaluates whether the frequency-domain characteristics of the audio evolve consistently over time. It is intended to capture artifacts such as abrupt changes in spectral brightness, sudden high-frequency noise, or discontinuities in the magnitude-spectrum structure.

We first compute the magnitude short-time Fourier transform of the waveform:
\begin{equation}
M_{f,t}
=
\left|
\operatorname{STFT}(x)_{f,t}
\right|,
\end{equation}
where $f$ and $t$ denote the frequency bin and time frame, respectively. The frame-wise spectral centroid is then extracted to characterize the center of mass of the frequency distribution and, consequently, the perceived brightness of the audio.

In addition, we calculate the root-mean-square variation between the magnitude spectra of adjacent frames:
\begin{equation}
q_t
=
\sqrt{
\frac{1}{F}
\sum_{f=1}^{F}
\left(
M_{f,t+1}-M_{f,t}
\right)^2
},
\end{equation}
where $F$ denotes the number of frequency bins. This feature measures the magnitude of frame-to-frame changes in spectral structure.

Let $\sigma_{cent}$ denote the standard deviation of the spectral-centroid sequence and $\sigma_{flux}$ denote the standard deviation of the frame-to-frame spectral-variation sequence. The spectral stability score is computed as:
\begin{equation}
S_{spec}
=
0.5\exp
\left(
-\frac{\sigma_{cent}}{900.0}
\right)
+
0.5\exp
\left(
-\frac{\sigma_{flux}}{0.6}
\right).
\end{equation}

A smaller $\sigma_{cent}$ indicates that the spectral brightness remains relatively consistent, while a smaller $\sigma_{flux}$ indicates smoother transitions in the magnitude-spectrum structure. Therefore, a higher spectral stability score suggests that the audio contains fewer abrupt frequency-domain changes or spectral discontinuities.

{\it Final Comprehensive Stability Score ($S_{stability}$):}
The final audio stability score is obtained by combining the four complementary sub-metrics through a weighted linear aggregation:
\begin{equation}
S_{stability}
=
0.30S_{spk}
+
0.20S_{en}
+
0.25S_{loud}
+
0.25S_{spec}.
\end{equation}

The weights are empirically assigned to reflect the relative importance and complementarity of the four stability dimensions. Speaker stability receives the highest weight because abrupt changes in speaker characteristics are particularly noticeable in speech-containing audio and often indicate severe generation artifacts. Perceptual loudness and spectral stability are assigned equal weights, as they respectively capture unnatural variations in perceived volume and frequency-domain structure. Energy stability is assigned a slightly lower weight because normalized RMS variation partially overlaps with the perceptual loudness measurement.

By integrating these complementary acoustic characteristics, the final score provides an overall estimate of temporal audio stability while retaining the individual sub-scores for fine-grained diagnosis of different types of audio artifacts.

\subsubsection{Purity.}

To assess the purity of generated audio and quantify the presence of unwanted background noise, static, and other noise-like artifacts, we employ a deep learning-based source separation approach. Specifically, a pre-trained Mel-band RoFormer separator~\cite{Su2021RoFormerET} is used to decompose the generated audio into multiple estimated stems.

Let $x(t)$ denote the original generated audio waveform. From the separator outputs, we identify the estimated clean-content stem $c(t)$ according to the corresponding stem labels. The residual component is then computed through sample-wise subtraction:
\begin{equation}
n(t)=x(t)-c(t).
\end{equation}

This construction preserves the exact waveform decomposition $x(t)=c(t)+n(t)$, where $n(t)$ represents the portion of the original waveform that is not retained in the estimated clean-content stem.

We subsequently calculate the Root Mean Square (RMS) amplitudes of the original waveform and the residual component, denoted by $\mathrm{RMS}_{x}$ and $\mathrm{RMS}_{n}$, respectively. A mixture-to-residual ratio, expressed in decibels, is calculated as:
\begin{equation}
\mathrm{SNR}
=
20\log_{10}
\left(
\frac{\mathrm{RMS}_{x}}
{\mathrm{RMS}_{n}+\epsilon}
\right),
\end{equation}
where $\epsilon=10^{-12}$ is introduced for numerical stability. When the residual RMS is zero, the implementation assigns an upper value of 100,dB.

A larger value indicates that the residual component has lower amplitude relative to the original audio, suggesting that fewer noise-like artifacts are identified by the separator. However, this measurement depends on the quality of the source separation model and should therefore be interpreted as a model-based estimate of audio purity.

To obtain a normalized purity score $S_{purity}\in[0,1]$, the SNR value is mapped using a five-level threshold function:
\begin{equation}
S_{purity}=
\begin{cases}
1.00, & \mathrm{SNR}\ge 35, \\
0.75, & 25\le \mathrm{SNR}<35, \\
0.50, & 15\le \mathrm{SNR}<25, \\
0.25, & 10\le \mathrm{SNR}<15, \\
0.00, & \mathrm{SNR}<10.
\end{cases}
\end{equation}

This discretized mapping reduces the sensitivity of the final score to small numerical fluctuations in the separation output while providing an interpretable purity rating at five quality levels.

\subsubsection{Acoustic Fullness.}

Traditional DSP metrics characterize spectral properties through statistics such as bandwidth or frequency-band energy, but they cannot reliably determine whether the perceived spectral richness is appropriate for a particular scene. For example, dialogue may naturally concentrate on mid frequencies, whereas music and impact sounds generally require broader frequency coverage. We therefore introduce Acoustic Fullness, a context-aware semantic metric based on a Large Multimodal Model.

We employ Gemini-2.5-Pro to jointly analyze the visual content and audio track of each generated video. The model first identifies the acoustic context, such as dialogue, nature, music, action, or ambient sound, and then evaluates whether the perceived energy distribution is appropriate across three frequency bands: low frequencies (20--250 Hz), associated with warmth and impact; mid frequencies (250 Hz--4 kHz), containing the core components of speech and most instruments; and high frequencies (4--20 kHz), contributing clarity and environmental detail. The evaluation is scene-adaptive and does not penalize limited spectral coverage when it is natural for the depicted content.

For each evaluation round, the model assigns an integer score:
\begin{equation}
S_{\mathrm{raw}}^{(k)} \in {0,1,2,3,4},
\end{equation}
where 0 indicates severe scene-inappropriate frequency loss or imbalance, 1 indicates substantial thinness, muddiness, or excessive band dominance, 2 indicates acceptable but noticeable spectral limitations, 3 indicates an overall appropriate distribution with minor deviations, and 4 indicates a natural and scene-appropriate frequency balance.

To reduce response-level variability, each video is evaluated multiple times. Given $K$ successful evaluation rounds, the normalized Acoustic Fullness score is computed as:
\begin{equation}
S_{\mathrm{fullness}}
=
\frac{1}{4K}
\sum_{k=1}^{K}
S_{\mathrm{raw}}^{(k)},
\end{equation}
where $K=3$ and $S_{\mathrm{fullness}}\in[0,1]$. The evaluator additionally returns the identified scene type, frequency-band assessments, detected issues, and a textual justification, enabling fine-grained diagnosis of scene-inappropriate spectral imbalance.

\subsection{Audio-Video Consistency}

\subsubsection{Subject Consistency.}

To evaluate whether the dominant visual subject and speaker identity remain consistent throughout a generated video, we introduce a multimodal Subject Consistency metric. Rather than computing a global average over the entire sequence, we partition the video timeline into speech-active intervals and non-speech gaps, evaluate visual and acoustic consistency within each interval, and aggregate the resulting scores according to interval duration.

We first extract the audio track and apply WhisperX~\cite{Bain2023WhisperXTS} to obtain word-level transcriptions and timestamps. The aligned words are grouped into speech segments according to sentence-ending punctuation and temporal pauses, while excessively short segments are merged or discarded to improve the reliability of subsequent speaker analysis. The remaining speech segments define the audio-active intervals, and the uncovered portions of the video timeline are treated as non-speech gap intervals.

For the visual modality, we extract an L2-normalized DINO~\cite{Zhang2022DINODW} embedding from every frame. Since the embeddings are computed from complete frames rather than explicitly cropped or tracked objects, they serve as a proxy for the appearance consistency of the dominant visual subject and the surrounding visual content. Let interval $k$ contain $N_k$ frames with embeddings
${e_{k,1},\ldots,e_{k,N_k}}$, and let $e_0$ denote the embedding of the first frame of the complete video. The visual consistency score is defined as:
\begin{equation}
\begin{split}
v_k 
&= \lambda_v \frac{1}{N_k} \sum_{j=1}^{N_k} \cos(e_{k,j},e_0) \\
&\quad + (1-\lambda_v) \frac{1}{N_k-1} \sum_{j=2}^{N_k} \cos(e_{k,j},e_{k,j-1}).
\end{split}
\end{equation}

The first term measures global appearance consistency relative to the beginning of the video, thereby capturing long-term visual drift. The second term measures local continuity between adjacent frames and penalizes abrupt frame-level appearance changes. Intervals containing fewer than two valid frames are excluded from visual scoring.

For the acoustic modality, we employ an ECAPA-TDNN speaker verification model~\cite{Desplanques2020ECAPATDNNEC}. Only speech segments whose duration exceeds a predefined minimum threshold are regarded as valid for speaker comparison. Let $k_0$ denote the index of the first valid speech segment, whose waveform $w_{k_0}$ is used as the global speaker anchor. For a subsequent valid speech segment $k$, we identify the closest preceding valid segment, denoted by $p(k)$, and calculate:
\begin{equation}
a_k
=
\lambda_a
\operatorname{sim}(w_k,w_{k_0})
+
(1-\lambda_a)
\operatorname{sim}(w_k,w_{p(k)}),
\end{equation}
where $\operatorname{sim}(\cdot,\cdot)$ denotes the speaker verification similarity. The global comparison evaluates whether the speaker identity remains consistent with the first reliable speech segment, while the local comparison measures continuity with the most recent reliable speaker observation.

For an audio-active interval with a valid acoustic score, the interval-level multimodal consistency score is computed as:
\begin{equation}
s_k=w_vv_k+w_aa_k.
\end{equation}

For non-speech intervals or intervals without a valid acoustic score, the metric relies on the visual consistency score:
\begin{equation}
s_k=v_k.
\end{equation}

Finally, the video-level Subject Consistency score is calculated by taking the duration-weighted average over all intervals with valid consistency scores:
\begin{equation}
    S_{\mathrm{subject}}
    =
    \frac{
        \sum_{k\in\mathcal{K}}s_kd_k
    }{
        \sum_{k\in\mathcal{K}}d_k
    },
\end{equation}
 where $d_k$ is the duration of interval $k$, and $\mathcal{K}$ denotes the set of intervals for which a valid interval-level score is available. Duration weighting ensures that longer portions of the video contribute proportionally more to the final result, while reducing the influence of extremely short temporal fragments.

In our implementation, we set the global-local balance parameters to $\lambda_v=\lambda_a=0.5$. For multimodal fusion, we use $w_v=0.7$ and $w_a=0.3$, assigning greater importance to visual appearance because it provides the primary cue for subject identity in the evaluated videos.

\subsubsection{Action Consistency.}

Currently, there is a distinct lack of dedicated supervised models for direct audio-visual alignment, as well as an absence of action classification models specifically designed for the audio domain. Although supervised models for video analysis exist, they are typically not tailored for fine-grained, task-specific action recognition. Consequently, when these models are employed to align visual actions with corresponding audio cues, they inevitably introduce alignment errors. Furthermore, these standard models and cross-modal metrics often fail to distinguish true physical actions from spurious visual changes, such as camera movements (e.g., panning, zooming, or reframing). To overcome these limitations and ensure precise synchronization between the audio cues and the visual content, we introduce a fine-grained evaluation metric driven by Large Multimodal Models (LMMs)~\cite{gemini3pro2024}.

The complete generated video, including both its visual content and audio narration, is provided to Gemini-2.5-Pro together with a carefully designed zero-shot prompt. The model evaluates whether the primary actions shown in the video are consistent with those described in the audio. Specifically, it considers the correspondence of action types, target objects, directions, repetition counts, durations, intensities, and motion rhythms. The metric focuses on the semantic and physical execution of the described actions. It does not assess frame-level audio-visual synchronization.

For each evaluation round $k$, the model assigns a raw score:
\begin{equation}
S_{\mathrm{raw}}^{(k)} \in {0,1,2,3,4},
\end{equation}

where a score of 0 indicates a severe mismatch that causes complete visual or narrative confusion. A score of 1 represents a severe mismatch where a physical action is recognizable, but it fundamentally contradicts the audio. A score of 2 denotes a correct semantic match of the action, but with numerous errors in critical details (e.g., wrong direction or target). A score of 3 indicates a semantic match with only minor detail deviations. Finally, a score of 4 denotes a near-perfect match with no detail errors, executing the exact described action. 

To reduce response-level variability, each video is evaluated over three independent rounds (i.e., $K=3$). The final normalized Action Consistency score is computed as:
\begin{equation}
S_{\mathrm{action}}
=\frac{1}{4K}
\sum_{k=1}^{K}
S_{\mathrm{raw}}^{(k)},
\end{equation}
where $S_{\mathrm{action}}\in[0,1]$ and $S_{\mathrm{raw}}^{(k)}$ denotes the raw score from the $k$-th evaluation round. By jointly considering the action category and its fine-grained attributes, Action Consistency provides an interpretable measure of whether the visual subject faithfully performs the actions described by the audio.

\subsubsection{Scene Consistency.}

To evaluate the macroscopic environmental alignment between the generated audio and visual content, we introduce the Scene Consistency metric. While Action Consistency focuses on dynamic foreground subjects, Scene Consistency assesses the static, atmospheric, and contextual coherence of the background environment. Conventional classification models are typically constrained by predefined task-specific labels and may therefore fail to capture scene-level semantics. For example, an audio classification model such as HTS-AT~\cite{Chen2022HTSATAH}, trained on AudioSet, may classify an audio track containing ocean-related narration simply as ``speech,'' without recognizing the underlying seaside context. To achieve semantic-level scene understanding, we employ a Large Multimodal Model (LMM)~\cite{gemini3pro2024} to jointly analyze the audio and visual content.

The Gemini-2.5-Pr evaluates scene alignment according to three dimensions inferred from narration, dialogue, environmental sounds, and other acoustic cues: 1) \textit{Location Type}, such as indoor or outdoor environments and public or private spaces; 2) \textit{Time of Day and Lighting}, such as morning, night, or sunset; and 3) \textit{Environmental Elements}, including weather conditions, ambient sounds, and scene-specific objects or props. The model is explicitly instructed to focus on environmental context while disregarding character actions and on-screen text.

For each evaluation round $k$, the LMM assigns a discrete score:
\begin{equation}
S_{\mathrm{raw}}^{(k)}\in{0,1,2,3,4},
\end{equation}
where a score of 1 is used as a neutral baseline when the audio does not imply a specific scene, such as audio consisting solely of background music without environmental or narrative cues. When a scene is implied, a score of 0 indicates a fundamental conflict between the audio-implied environment and the visual scene. A score of 2 indicates that the broad scene category is consistent, but important attributes, such as weather, lighting, or atmosphere, conflict. A score of 3 represents general consistency with only minor environmental deviations, while a score of 4 indicates high consistency in location, time, lighting, atmosphere, and other environmental elements.

To reduce response-level variability, each video is evaluated over $K$ independent rounds, where $K$ denotes the number of evaluations and is set to $3$ in our experiments. The final normalized Scene Consistency score is computed as:
\begin{equation}
S_{\mathrm{scene}}
=
\frac{1}{4K}
\sum_{k=1}^{K}
S_{\mathrm{raw}}^{(k)},
\end{equation}
where $S_{\mathrm{scene}}\in[0,1]$.

\subsubsection{Causality Consistency.}

To evaluate the logical integrity of temporal events in generated videos, we introduce the Causality Consistency metric. While spatial and scene metrics evaluate environmental alignment, causality consistency strictly measures whether the causal relationships between sequential events are reasonable, observable, and continuous. However, traditional supervised models inherently lack the capability to comprehend complex logical causalities, and standard frame-by-frame analysis often struggles with long-term temporal reasoning. To overcome these limitations, we leverage Large Multimodal Models (LMMs)~\cite{gemini3pro2024} to perform a direct, video-level semantic analysis. The model is specifically prompted to disregard superficial aspects such as object scale or audio-material plausibility, focusing purely on the underlying logic of the event chain.

The evaluation requires the LMM to assess the video sequence across three core dimensions: 1) {\it Precondition-Result Matching}, which verifies if a specific action visibly triggers its corresponding expected effect (e.g., pouring liquid must cause a visible rise in a cup's water level); 2) {\it Event Sequence Logic}, which ensures chronological correctness where the cause strictly precedes the effect without temporal contradictions; and 3) {\it State Change Continuity}, which checks for observable, continuous visual transitions between states, penalizing the unexplained appearance or disappearance of objects. To enforce rigorous and interpretable evaluation, the LMM operates under a structured inference pipeline, explicitly extracting identified actions, causal pairs, and specific logical violations into a standardized JSON format before calculating the final score.

Following a hierarchical decision flow, the LMM assigns a raw discrete score $S_{raw} \in \{0, 1, 2, 3, 4\}$ to quantify causality consistency. A score of 0 represents a severely broken event chain, where causes have no results or results have no causes, rendering the narrative impossible to comprehend. A score of 1 indicates frequent violations, where the sequence is disordered and key causal relationships fail repeatedly (e.g., multiple actions yield no visible effects). A score of 2 denotes abrupt transitions, where the main causal chain is established, but it suffers from instantaneous state changes, lacking a visible transitional process, or occasional sequence reversals. A score of 3 represents minor flaws, where the causality is generally reasonable and small timing issues or minor visual glitches do not obstruct the overall narrative logic. Finally, a score of 4 signifies high consistency, where the trigger-response paradigm is perfectly clear, state changes exhibit a continuous and visible process, and the chronological sequence remains flawlessly logical.

To reduce evaluation variance and integrate this metric into our broader framework, each video is assessed over three independent rounds (i.e., $K=3$). The final normalized causality consistency score $S_{causality} \in [0, 1]$ is computed by averaging and scaling the raw scores from these rounds:
\begin{equation}
    S_{causality} = \frac{1}{4K} \sum_{k=1}^{K} S_{raw}^{(k)},
\end{equation}
where $S_{raw}^{(k)}$ denotes the raw discrete score from the $k$-th evaluation round.

\subsubsection{Scale Consistency.}

To evaluate the physical and acoustic alignment between the visual content and its accompanying audio, we introduce the Scale Consistency metric. Scale consistency assesses whether the perceived loudness, intensity, and weight of the audio elements appropriately match the physical magnitude of the depicted visual subjects and events. In general, acoustic scale positively correlates with physical magnitude; for instance, a massive explosion naturally generates a much louder sound than a minor one. However, the real world frequently presents counter-intuitive scenarios. For example, while a standard car is significantly larger physically than a motorcycle, the latter often produces a much louder and more intense engine roar. Existing supervised models typically fail to comprehend such complex, context-dependent semantic correspondences, often defaulting to a naive size-to-loudness heuristic. Because determining the correct acoustic weight for a visual event requires this nuanced physical reasoning and deep semantic understanding, we employ Large Multimodal Models (LMMs)~\cite{gemini3pro2024} to conduct this evaluation.

The evaluation requires the LMM to first explicitly describe the visual scene---identifying the specific subjects, their semantic nature, and their physical magnitude---and the audio track, focusing on loudness, intensity, and acoustic weight. Crucially, the LMM is prompted to evaluate alignment based on the expected acoustic profile of the specific object, rather than a rigid size-to-loudness mapping. Based on this observation, the LMM assigns a raw discrete score $S_{raw} \in \{0, 1, 2, 3, 4\}$ to quantify scale consistency. A score of 0 denotes a complete inconsistency, where the audio scale entirely contradicts the inherent physical and semantic nature of the visual subject (e.g., a massive explosion paired with a faint pop, or a standard car producing the disproportionately deafening roar of a heavy motorcycle). A score of 1 indicates an inconsistent pairing that is fundamentally mismatched with the object's expected acoustic weight, significantly undermining believability. A score of 2 represents a marginally consistent pairing, which is somewhat aligned but exhibits notable shortcomings in conveying the correct sense of magnitude for that specific entity. A score of 3 indicates mostly consistent audio-visual scaling, with only minor discrepancies from the expected acoustic profile. Finally, a score of 4 signifies perfect consistency, where the audio scale is in complete harmony with the visual scale, accurately and convincingly reflecting the inherent physical intensity and semantic identity of the events.

To reduce evaluation variance and integrate this metric into our broader framework, each video is assessed over three independent rounds (i.e., $K=3$). The final normalized scale consistency score $S_{scale} \in [0, 1]$ is computed by averaging and scaling the raw scores from these rounds:
\begin{equation}
    S_{scale} = \frac{1}{4K} \sum_{k=1}^{K} S_{raw}^{(k)},
\end{equation}
where $S_{raw}^{(k)}$ denotes the raw discrete score from the $k$-th evaluation round.

\subsubsection{Spatial Consistency.}

The Spatial Consistency evaluates whether the temporal evolution of visually prominent objects is compatible with variations in the overall acoustic intensity. This dimension is motivated by a common spatial cue in real-world audio-visual scenes: when prominent objects move closer to the camera, their projected sizes tend to increase, while the overall acoustic intensity may exhibit a corresponding increase; conversely, objects moving farther away generally appear smaller and may be accompanied by attenuated sound. Although object scale and global audio loudness are only approximate indicators of physical distance, their temporal trends provide a practical cue for identifying implausible spatial dynamics in generated videos.

For the visual modality, we employ a YOLO-based detector~\cite{Ge2021YOLOXEY} together with ByteTrack~\cite{Zhang2021ByteTrackMT} to continuously track foreground objects. The bounding-box area ratio is used as a visual proxy for apparent object proximity, since an object generally occupies a larger portion of the image as it approaches the camera. In scenes containing multiple valid tracks, we aggregate their area ratios according to both detection confidence and relative object size, producing a scene-level trajectory $s_{\mathrm{scene}}(t)$. This aggregation emphasizes reliable and visually prominent foreground objects while reducing the influence of small or uncertain detections. We further apply a logarithmic transformation:
\begin{equation}
v(t)=\ln\left(s_{\mathrm{scene}}(t)+\epsilon\right),
\end{equation}
where $\epsilon$ is a small constant for numerical stability. The logarithmic mapping suppresses excessively large scale variations and provides a more stable representation of relative foreground motion.

For the audio modality, we compute a local loudness trajectory $A(t)$ in LUFS using overlapping temporal windows. The resulting sequence represents the temporal variation of the overall acoustic intensity rather than the loudness of an explicitly localized sound source. Since the visual and audio measurements are obtained at different temporal resolutions, the audio trajectory is interpolated to the video frame timestamps to establish frame-level alignment.

Both trajectories may contain short-term fluctuations caused by bounding-box jitter, temporary tracking instability, background noise, or abrupt local changes in the audio signal. We therefore smooth the visual and audio sequences using an Exponential Moving Average:
\begin{equation}
x_s(t)=\alpha x(t)+(1-\alpha)x_s(t-1),
\end{equation}
where $x\in{v,A}$. We then compute their first-order temporal differences, $\Delta v(t)$ and $\Delta A(t)$, which characterize whether the apparent object scale and audio loudness are increasing or decreasing at each moment. 

Rather than measuring a single global correlation over the entire video, we evaluate whether the two modalities exhibit locally consistent directions of change. A global correlation may be dominated by a few large variations and may fail to distinguish temporally localized inconsistencies. In contrast, directional agreement directly examines whether visual approach or recession is accompanied by a compatible increase or decrease in acoustic intensity.

To avoid treating minor fluctuations as meaningful motion, the visual and audio derivatives are discretized into increasing, decreasing, and static states using modality-specific dead zones. The corresponding thresholds are adaptively estimated from the derivative distributions using the Median Absolute Deviation, allowing the evaluation to account for the noise level of each video. The Spatial Consistency Score is then computed over frames in which both modalities exhibit significant changes:
\begin{equation}
S_{\mathrm{spatial}}
=
\frac{
\sum_t
\mathbb{I}\left(
D_v(t)=D_a(t)
\land D_v(t)\neq0
\land D_a(t)\neq0
\right)}
{
\sum_t
\mathbb{I}\left(
D_v(t)\neq0
\land D_a(t)\neq0
\right)},
\end{equation}
where $D_v(t)$ and $D_a(t)$ denote the discretized visual and audio change directions, respectively, and $\mathbb{I}(\cdot)$ is the indicator function. Restricting the computation to jointly active frames prevents static or ambiguous intervals from artificially increasing the score.

For videos with valid object trajectories and jointly active frames, $S_{\mathrm{spatial}} \in [0,1]$. A high score indicates that the apparent motion of the object and the variation in acoustic intensity exhibit consistent directional dynamics, while a low score indicates that their changes are frequently opposed. 

\subsubsection{Atmosphere Consistency.}

To evaluate the atmospheric and tonal alignment between the visual content and its accompanying background music or audio, we introduce the Atmosphere Consistency metric. Atmospheric consistency assesses whether the emotional tone, mood, and overall ``vibe'' of the audio elements appropriately match the semantic context of the depicted visual scene. While existing supervised, semi-supervised, or self-supervised frameworks, such as AudioCLIP~\cite{Guzhov2021AudioclipEC}, standard Audio-Visual Emotion Recognition (AVER) networks~\cite{Tzirakis2017EndtoEndME}, or conventional sound classifiers like VGGish~\cite{Hershey2016CNNAF}, are proficient at detecting explicit audio-visual correspondence or discrete emotional categories, they consistently fall short in capturing complex, high-level affective semantics and abstract atmospheric nuances. Because determining the correct atmospheric tone for a visual sequence fundamentally requires this deep affective reasoning and high-level semantic understanding, we employ Large Multimodal Models (LMMs)~\cite{gemini3pro2024} to conduct this evaluation.

The evaluation requires the LMM to first explicitly describe the visual scene---specifically noting the observable events and visual mood---and the audio track, focusing on rhythm, tone, and auditory atmosphere. Based on this dual observation, the LMM assigns a raw discrete score $S_{raw} \in \{0, 1, 2, 3, 4\}$ to quantify atmospheric consistency. A score of 0 denotes a completely inconsistent pairing, where the visual and audio atmospheres are entirely contradictory or nonsensical in combination (e.g., a somber, tragic visual tone paired with upbeat, cheerful music). A score of 1 indicates an inconsistent pairing where the visual and audio atmospheres are noticeably mismatched, significantly undermining the viewing experience. A score of 2 represents a marginally consistent pairing, which is somewhat aligned but exhibits notable shortcomings in conveying the correct emotional tone. A score of 3 indicates mostly consistent audio-visual atmospheres, which are generally well-matched with only minor discrepancies. A score of 4 signifies perfect consistency, where the visual and audio atmospheres are in complete harmony and complement each other excellently.

To reduce response-level variability, each video is evaluated over $K$ independent rounds, where $K$ denotes the number of evaluations and is set to $3$ in our experiments. The final normalized Atmospheric Consistency score is computed as:
\begin{equation}
S_{\mathrm{atmos}}
=
\frac{1}{4K}
\sum_{k=1}^{K}
S_{\mathrm{raw}}^{(k)},
\end{equation}
where $S_{\mathrm{atmos}} \in [0,1]$ and $K=3$.

\subsubsection{Lip Synchronization.}

To evaluate whether the visible mouth movements of a speaking subject are temporally aligned with the corresponding speech signal, we employ SyncNet~\cite{chung2016out} to construct a Lip Synchronization metric. SyncNet maps short visual face tracks and audio segments into a shared embedding space and estimates their temporal correspondence by comparing audio--visual features under different temporal shifts. Based on the SyncNet outputs, we jointly consider the audio--visual embedding distance and the estimated temporal offset to obtain a normalized synchronization score for each video.

Given an input video, we first apply the SyncNet preprocessing pipeline to extract the audio signal, detect the facial regions, and construct the visual face tracks required for synchronization analysis. SyncNet then compares the visual and acoustic embeddings over a range of candidate temporal shifts and returns two measurements used by our metric: the estimated temporal offset $o$ and the lip-sync error distance $d$, commonly denoted as LSE-D.

The temporal offset $o$ represents the number of frames by which the audio and visual streams are displaced relative to their most likely alignment. Since the direction of the displacement does not affect synchronization quality, we use the absolute offset $|o|$, where a smaller value indicates better temporal alignment. LSE-D measures the distance between the aligned audio and visual embeddings, with a smaller value indicating stronger correspondence between the speech signal and the visible mouth motion.

We first transform LSE-D into a normalized distance-based synchronization score. In our implementation, videos with an LSE-D value below $9$ receive the maximum distance score. When LSE-D increases from $9$ to $16$, the score decreases linearly from $1$ to $0$. Values greater than or equal to $16$ receive a score of $0$. The distance-based score is defined as:
\begin{equation}
q(d) = \begin{cases} 1, & d < 9, \\[4pt] \max\left(0, 1-\dfrac{d-9}{7}\right), & d \geq 9. \end{cases}
\label{eq:lip_distance_score}
\end{equation}

This piecewise transformation treats sufficiently small embedding distances as reliable audio--visual correspondence, while progressively penalizing larger discrepancies between the acoustic and visual representations.

Although LSE-D measures audio--visual correspondence after searching over candidate temporal shifts, a video may still obtain a relatively small embedding distance under a noticeably shifted alignment. We therefore introduce an additional offset-dependent penalty to explicitly account for temporal displacement between speech and mouth movement. The penalty increases linearly with the absolute offset and is capped when the displacement reaches $10$ frames:
\begin{equation}
p(o) = \frac{1}{2}\min\left(1,\frac{|o|}{10}\right).
\label{eq:lip_offset_penalty}
\end{equation}

When $o=0$, the audio and visual streams are aligned without any offset penalty. As $|o|$ increases from $0$ to $10$ frames, the penalty increases linearly from $0$ to $0.5$. When the absolute offset reaches or exceeds $10$ frames, the penalty remains fixed at $0.5$. Therefore, the temporal-offset term can reduce the distance-based score by at most $50\%$.

The final Lip Synchronization score is obtained by multiplying the distance-based score by the remaining proportion after applying the offset penalty:
\begin{equation}
S_{\mathrm{lip}} = q(d)\left[1-\frac{1}{2}\min\left(1,\frac{|o|}{10}\right)\right].
\label{eq:lip_sync_score}
\end{equation}

The resulting score is bounded within $[0,1]$, where a larger value indicates stronger synchronization between the speech signal and visible mouth motion. This formulation jointly evaluates embedding-level audio--visual correspondence and explicit temporal alignment. A video can receive a high score only when its audio and visual embeddings are sufficiently close and their estimated temporal displacement is small. Consequently, a video with a low LSE-D value is still penalized when its optimal correspondence requires a large temporal shift, while a temporally aligned video cannot obtain a high score when the acoustic and visual embeddings are substantially inconsistent.

\subsubsection{Time Synchronization.}

To evaluate the temporal alignment between the visual and audio streams, we introduce a hybrid clip-level Time Synchronization metric. The metric combines a learned audio--visual synchronization model with a low-level event-correlation measure and adaptively selects the more appropriate signal according to the content of each clip. This design is motivated by the observation that learned synchronization models may become less reliable when explicit facial motion cues are weak, such as when no sufficiently visible face is present or when the visual dynamics are subtle. In such cases, correlations between acoustic energy changes and visual motion provide a complementary cue for estimating temporal consistency.

Given an input video, we divide it into fixed-duration temporal clips of $5$ seconds. This clip length follows the temporal input configuration used during Synchformer training, for which a $5$-second window provides a suitable balance between sufficient audio--visual context and stable synchronization estimation. For each clip $C_k$, we compute a face visibility ratio $r_{f,k}$ and a speech-span ratio $r_{s,k}$. The face visibility ratio is defined as the proportion of sampled frames in which a valid face with sufficient spatial resolution is detected. The speech-span ratio is obtained from speech segments detected by a voice activity detection model and measures the temporal span between the earliest and latest detected speech activity within the clip, normalized by the clip duration.

When a clip contains sufficient speech activity and a clearly visible face, we evaluate its synchronization using a pretrained Synchformer model~\cite{Iashin2024SynchformerES}. Synchformer predicts a probability distribution over candidate temporal offsets between the audio and visual streams. We define the learned synchronization score as the probability assigned to the zero-offset class:
\begin{equation}
s_{\mathrm{sync},k}
=
P\left(\Delta t = 0 \mid C_k\right),
\label{eq:synchformer_score}
\end{equation}
where a larger value indicates that the audio and visual tracks are more likely to be temporally aligned.

For clips without sufficiently reliable face or speech cues, or when the Synchformer confidence is low, we instead compute an event-based synchronization score. Let $v_t$ denote the mean absolute pixel difference between two consecutive frames, which represents the magnitude of visual motion. Let $a_t$ denote the root mean square audio energy associated with the corresponding video frame. To reduce the influence of background noise and silence, we first identify audio frames whose RMS energy exceeds a fixed proportion of the maximum RMS energy within the clip. We then retain the continuous temporal span bounded by the first and last active audio frames.

Within this temporal span, we compute the Pearson correlation coefficient between the visual-motion sequence and the audio-energy sequence:
\begin{equation}
\rho_k
=
\frac{
\sum_t
\left(a_t-\bar{a}\right)
\left(v_t-\bar{v}\right)
}{
\sqrt{
\sum_t\left(a_t-\bar{a}\right)^2
\sum_t\left(v_t-\bar{v}\right)^2
}
}.
\label{eq:event_correlation}
\end{equation}

The correlation coefficient is subsequently mapped from $[-1,1]$ to $[0,1]$:
\begin{equation}
s_{\mathrm{event},k}
=
\max
\left(
0,
\min
\left(
1,
\frac{\rho_k+1}{2}
\right)
\right).
\label{eq:event_sync_score}
\end{equation}

A high event-based score indicates that changes in acoustic energy are temporally correlated with changes in visual motion. This formulation is particularly useful for clips in which facial motion cannot be reliably observed.

The final score $s_k$ of each clip is selected through a hybrid routing strategy. Synchformer is used when the clip contains sufficient face visibility and speech activity and its zero-offset prediction is sufficiently confident. Otherwise, the metric uses the event-based synchronization score whenever a valid audio--motion correlation can be computed. If event correlation is unavailable after a Synchformer prediction has already been obtained, the Synchformer score is retained. Clips for which neither synchronization signal can be computed are excluded from aggregation.

The video-level Time Synchronization score is obtained by averaging the scores of all valid clips:
\begin{equation}
S_{\mathrm{time}}
=
\frac{1}{|\mathcal{K}_{\mathrm{valid}}|}
\sum_{k\in\mathcal{K}_{\mathrm{valid}}}
s_k,
\label{eq:time_sync_score}
\end{equation}
where $\mathcal{K}_{\mathrm{valid}}$ denotes the set of clips for which a valid synchronization score is available. Since both the Synchformer probability and the normalized event-correlation score lie within $[0,1]$, the final video-level score is also bounded within $[0,1]$, with a larger value indicating better temporal alignment between the audio and visual streams.

In our implementation, the face visibility threshold is set to $\tau_f=0.3$, the speech-span threshold is set to $\tau_s=0.4$, and the Synchformer fallback threshold is set to $\tau_{\mathrm{fallback}}=0.4$. For event-based synchronization, audio frames whose RMS energy exceeds $20\%$ of the maximum RMS energy within the clip are used to determine the active temporal span.

\subsubsection{Multi-Shot Consistency.}

To evaluate the temporal coherence and semantic continuity across distinct camera shots in generated videos, we introduce a multimodal Multi-Shot Consistency metric. We use precomputed shot boundaries obtained with TransNet~\cite{Soucek2020TransNetVA} to partition each video into a sequence of discrete, non-overlapping camera shots. When valid shot boundaries are unavailable or fewer than two reliable shots remain after filtering extremely short segments, the video is divided into fixed-duration temporal windows as a fallback. Rather than computing naive frame-by-frame differences, our method evaluates transitions between adjacent shots by jointly measuring visual-semantic and acoustic continuity.

For the visual modality, we employ ViCLIP~\cite{Wang2023InternVidAL} to extract video-level semantic representations. For a pair of adjacent shots, denoted by $k$ and $k+1$, we compute both an overall shot-level similarity and a local boundary-level similarity. The overall representation of each shot is obtained by averaging the ViCLIP embeddings of uniformly sampled clips within that shot, while the boundary representations are extracted from short clips immediately before and after the shot transition. The visual consistency score is defined as:
\begin{equation}
v_k = (1-\lambda_e)\cos(\bar{f}_k,\bar{f}_{k+1}) + \lambda_e\cos(f_k^{\mathrm{tail}},f_{k+1}^{\mathrm{head}}),
\label{eq:multishot_visual}
\end{equation}
where $\bar{f}_k$ and $\bar{f}_{k+1}$ denote the average ViCLIP embeddings of the two shots, while $f_k^{\mathrm{tail}}$ and $f_{k+1}^{\mathrm{head}}$ denote the embeddings of the clips adjacent to their shared boundary. The $\lambda_e=0.2$ controls the contribution of local transition continuity relative to global shot-level semantic consistency.

For the audio modality, we jointly evaluate speaker identity and general acoustic-semantic continuity. We employ an ECAPA-TDNN speaker verification model~\cite{Desplanques2020ECAPATDNNEC} to compare speaker characteristics across adjacent shots and CLAP~\cite{Wu2022LargeScaleCL} to measure the semantic similarity of their acoustic content. The audio consistency score is formulated as:
\begin{equation}
a_k = \gamma_{\mathrm{spk}}^{(k)}\cos(w_k,w_{k+1}) + \gamma_{\mathrm{sem}}^{(k)}\cos(c_k,c_{k+1}),
\label{eq:multishot_audio}
\end{equation}
where $w_k$ and $w_{k+1}$ are speaker representations, and $c_k$ and $c_{k+1}$ are CLAP audio embeddings. The fusion weights $\gamma_{\mathrm{spk}}^{(k)}$ and $\gamma_{\mathrm{sem}}^{(k)}$ are adaptively determined according to the acoustic categories predicted by an AudioSet-based scene classifier. For speech-dominant shot pairs, greater emphasis is placed on speaker identity, whereas music- or environment-dominant pairs rely more strongly on general acoustic-semantic continuity.

The visual and audio consistency scores are then combined into a raw multimodal score:
\begin{equation}
\tilde{s}_k = \alpha v_k + (1-\alpha)a_k,
\label{eq:multishot_raw_fusion}
\end{equation}
where $\alpha=0.8$ controls the balance between visual and acoustic continuity. For silent or low-energy audio intervals, the audio contribution is removed or reduced to prevent unreliable acoustic features from introducing unnecessary penalties. When no valid audio score is available, the transition score is determined solely by the visual component.

Because the underlying cosine similarities lie within $[-1,1]$, the raw multimodal score $\tilde{s}_k$ is mapped to $[0,1]$ and explicitly clipped to ensure a valid normalized score:
\begin{equation}
s_k =
\max\left(
0,
\min\left(
1,
\frac{\tilde{s}_k+1}{2}
\right)
\right).
\label{eq:multishot_normalized}
\end{equation}

A larger value of $s_k$ indicates stronger semantic and acoustic continuity between the two adjacent shots.

Finally, the video-level Multi-Shot Consistency score is computed as a duration-weighted average over all adjacent shot pairs:
\begin{equation}
S_{\mathrm{multi\text{-}shot}}
=
\frac{
\sum_k s_k d_k
}{
\sum_k d_k
},
\label{eq:multishot_final}
\end{equation}
where $d_k=\min(|T_k|,|T_{k+1}|)$ is the duration of the shorter shot in the adjacent pair. This weighting strategy reduces the influence of extremely short or spurious shots while allowing transitions involving sufficiently long shots to contribute proportionally to the final evaluation. Since every transition score $s_k$ is normalized to $[0,1]$, the resulting video-level score is also bounded within $[0,1]$, where a higher value indicates stronger cross-shot visual-semantic and acoustic continuity.

\subsubsection{Audio-Video Plausibility.}

To evaluate whether the visual content is semantically plausible with respect to the accompanying audio, we introduce an Audio-Video Plausibility metric. Rather than computing a global similarity over the entire video, which may be strongly affected by silent or low-energy intervals, we focus on temporally localized windows containing relatively prominent acoustic events. This design enables the metric to assess whether meaningful sounds are accompanied by semantically compatible visual content within the corresponding temporal context.

Given an input video, we divide its audio track into fixed-duration temporal windows of $2$ seconds, following the temporal input configuration adopted in our ImageBind-based implementation. This window length provides sufficient local acoustic context while preserving the temporal localization of short audio-visual events.

For each window $i$, we compute its root mean square audio energy $E_i$. To identify sound-concentrated intervals, we retain windows whose energy exceeds a fixed proportion of the maximum window-level energy in the video:
\begin{equation}
\mathcal{W}
=
\left\{
i
\mid
E_i
\geq
\tau
\max_j E_j
\right\},
\label{eq:plausibility_active_windows}
\end{equation}
where $\tau$ is a relative energy threshold. This adaptive selection reduces the influence of non-informative silent or low-energy periods while preserving the most acoustically salient portions of the video.

For each retained window $i\in\mathcal{W}$, we use ImageBind~\cite{girdhar2023imagebind} to extract audio and visual representations in a shared multimodal embedding space. The audio segment within the window is converted into a Mel-spectrogram and encoded as an acoustic representation. At the same time, we uniformly sample $N$ visual frames from the corresponding temporal interval and obtain their ImageBind visual embeddings:
\begin{equation}
V_i
=
\left\{
v_{i,1},
v_{i,2},
\ldots,
v_{i,N}
\right\}.
\end{equation}

Let $a_i$ denote the audio representation of window $i$. Because a short acoustic event, such as a collision, vocalization, or impact, may correspond most strongly to only one of the sampled frames, averaging the similarities across all frames could dilute the relevant audio-visual correspondence. We therefore define the local plausibility score as the maximum cosine similarity between the audio representation and the sampled visual representations:
\begin{equation}
p_i
=
\max_{v\in V_i}
\cos\left(v,a_i\right).
\label{eq:local_av_plausibility}
\end{equation}

This maximum-similarity operation allows the metric to capture temporally localized correspondences between brief sound events and their associated visual content without requiring the event to remain visible in the entire window.

The raw video-level plausibility score is computed as the arithmetic mean of the valid local scores across the selected sound-concentrated windows:
\begin{equation}
\widetilde{S}_{\mathrm{plausibility}}
=
\frac{1}{|\mathcal{W}_{\mathrm{valid}}|}
\sum_{i\in\mathcal{W}_{\mathrm{valid}}}
p_i,
\label{eq:raw_av_plausibility}
\end{equation}
where $\mathcal{W}_{\mathrm{valid}}$ denotes the subset of selected windows for which both valid audio and visual representations can be extracted.

Since cosine similarity lies within $[-1,1]$, the raw score is subsequently mapped and clipped to the range $[0,1]$:

\begin{equation}
S_{\mathrm{plausibility}}
=
\max\left(
0,
\min\left(
1,
\frac{
\widetilde{S}_{\mathrm{plausibility}}+1
}{2}
\right)
\right).
\label{eq:normalized_av_plausibility}
\end{equation}

A higher Audio-Video Plausibility score indicates stronger semantic correspondence between prominent acoustic events and the visual content occurring within the same temporal intervals. By emphasizing sound-concentrated regions and localized frame-level correspondences, the metric reduces the influence of uninformative low-energy periods and provides a more targeted assessment of whether the generated visual events plausibly explain the accompanying audio.

\subsection{Condition Consistency}

\subsubsection{Text-Video Consistency.}

To evaluate the condition consistency between the generated video and the input text prompt, we introduce a Text-Video Consistency metric based on ViCLIP~\cite{Wang2023InternVidAL}. Instead of encoding the entire video into a single global representation, we uniformly divide it into $M=4$ temporal segments and independently encode each segment using the ViCLIP video encoder. The resulting L2-normalized visual embeddings are denoted by $\{v_i\}_{i=1}^{M}$. We divide each video into four uniformly distributed temporal segments to ensure coverage of the entire video while increasing the likelihood of capturing distinct shots or semantic events occurring at different temporal locations.

The input prompt contains up to two valid shot-level textual descriptions. Each description is independently encoded and L2-normalized using the ViCLIP text encoder. We denote the resulting text embeddings by $\{t_j\}_{j=1}^{N'}$, where $N'$ is the number of non-empty textual descriptions and $N' = 2$.

For each textual description $t_j$, we calculate its similarity with every video-segment embedding $v_i$ as
\begin{equation}
c_{j,i}
=
\frac{v_i^{\top} t_j}
{\lVert v_i \rVert_2 \lVert t_j \rVert_2},
\qquad
i \in \{1,\ldots,M\}.
\label{eq:text_video_segment_similarity}
\end{equation}

Each textual description is compared with all video segments rather than being assigned to a fixed temporal interval. This allows the metric to identify the segments that best represent the corresponding semantic content, regardless of variations in event position or duration.

For each textual description, we retain the $K=2$ highest segment-level similarities. Let $\mathcal{S}_j$ denote the set containing these two similarities. Selecting the two best-matching segments reduces the influence of irrelevant temporal regions while preventing the score from being determined by a single potentially incidental high-similarity segment. The consistency score for the $j$-th textual description is calculated as
\begin{equation}
s_j
=
\frac{1}{K}
\sum_{c \in \mathcal{S}_j} c,
\qquad
K=2.
\label{eq:text_video_description_score}
\end{equation}

The raw video-level consistency score is obtained by averaging the scores of all valid textual descriptions:
\begin{equation}
S_{\mathrm{raw}}
=
\frac{1}{N'}
\sum_{j=1}^{N'} s_j.
\label{eq:text_video_raw_score}
\end{equation}

Since the similarity score lies in the range $[-1,1]$, we linearly normalize the raw score into $[0,1]$:
\begin{equation}
S_{\mathrm{TV}}
=
\frac{S_{\mathrm{raw}}+1}{2}.
\label{eq:text_video_final_score}
\end{equation}

A higher $S_{\mathrm{TV}}$ indicates stronger semantic consistency between the generated video and the input textual descriptions.

\subsubsection{Text-Audio Consistency.}

To evaluate the semantic alignment between a complex multi-shot input prompt and the generated audio track, we introduce a fine-grained, temporally-aware Text-Audio Consistency metric based on CLAP~\cite{Wu2022LargeScaleCL}. Instead of compressing the entire audio track into a single global representation, which risks conflating distinct acoustic events from different shots and is constrained by the audio encoder's limited input duration, we employ a localized, sliding-window evaluation approach. This design is specifically tailored for multi-shot prompts, ensuring that sequences of speech, sound effects, or background music are independently and accurately evaluated.

The evaluation begins by parsing the text descriptions and processing the continuous audio track. First, the audio descriptions are extracted from the generation prompt and organized chronologically by two consecutive shots. Let $q_j$ denote the audio description associated with shot $j$, where $j \in \{1,2\}$. These descriptions are encoded via the CLAP text encoder and $\ell_2$-normalized to produce text embeddings $t_j$. Concurrently, the complete audio track is converted to a mono waveform at a 48\,kHz sampling rate and partitioned into overlapping temporal segments using a sliding window of duration $W=5.0$\,s and a hop size of $H=2.5$\,s. Each window is then encoded into an $\ell_2$-normalized audio embedding $a_i$. To measure local semantic alignment, we compute the cosine similarity between each audio window and the shot-level text embedding:
\begin{equation}
    c_{i,j}
    =
    \frac{
        a_i^{\top} t_j
    }{
        \lVert a_i\rVert_2
        \lVert t_j\rVert_2
    },
    \qquad
    i\in\{1,\ldots,M\}.
\end{equation}
where $M$ is the total number of segmented audio windows.

Unlike some approaches that explicitly filter out silent periods, we retain all low-energy windows, as the absence of requested audio content is itself a critical indicator of text-audio consistency. However, because a target acoustic event (e.g., a brief sound effect) may occupy only a fraction of the complete track, directly averaging all window similarities would unjustly dilute the score with unrelated temporal regions. To prevent this, we aggregate the scores using a robust Top-$K$ strategy. Let $\mathcal{S}_{j,K}$ denote the subset of the $K$ highest similarities between the $j$-th shot-level description and all audio windows. The consistency score for shot $j$ is calculated as:
\begin{equation}
r_j = \frac{1}{K_j} \sum_{c \in \mathcal{S}_{j,K}} c,
\end{equation}
where $K_j = \min(K,M)$. By default, we set $K=1$, allowing the metric to seamlessly identify the single audio segment that best executes the corresponding shot-level instruction.

Finally, the video-level raw Text-Audio Consistency score is derived by aggregating the available shot-level scores. Let $\mathcal{J}$ represent the set of shots containing valid audio descriptions. When both descriptions are present, they contribute equally. The raw score is computed as:
\begin{equation}
S_{\mathrm{raw}} = \frac{1}{|\mathcal{J}|} \sum_{j \in \mathcal{J}} r_j.
\end{equation}

Given that the underlying cosine similarities lie within $[-1, 1]$, we normalize the final Text-Audio Consistency score to uniformly map to $[0, 1]$:
\begin{equation}
S_{\mathrm{TA}} = \frac{S_{\mathrm{raw}} + 1}{2}.
\end{equation}
By ensuring that localized acoustic content is explicitly matched against temporally appropriate text instructions, a higher $S_{\mathrm{TA}}$ score strictly indicates superior and more coherent semantic adherence to the multi-shot prompt.

\subsubsection{Text-AV Consistency.}

This evaluates whether the generated visual and audio events jointly follow the prompt-specified semantics and temporal intervals. This metric is designed for temporally structured prompts containing multiple consecutive events, where the generated content should not only include the required visual and acoustic elements, but also present them within the intended narrative phases.

Given an input prompt containing $N$ temporally annotated event segments, the $i$-th segment is defined by a start time $s_i$, an end time $e_i$, a visual description $t_i^{v}$, and an audio description $t_i^{a}$. We first apply TransNetV2~\cite{Soucek2020TransNetVA} to detect the shot boundaries of the generated video. The detected boundaries are then merged into exactly $N$ consecutive video segments so that each prompt segment is paired with one generated segment. Let $\hat{s}_i$ and $\hat{e}_i$ denote the start and end times of the generated video segment corresponding to the $i$-th prompt segment. When the detected shot boundaries are insufficient to construct $N$ segments, the video is uniformly divided into $N$ segments.

For each segment, we first evaluate whether the generated event occurs within the temporal interval specified by the prompt. We compute the one-dimensional Intersection over Union between the expected interval $[s_i,e_i]$ and the generated interval $[\hat{s}_i,\hat{e}_i]$:
\begin{equation}
\operatorname{IoU}_i
=
\frac{
\max\left(
0,
\min(e_i,\hat{e}_i)-\max(s_i,\hat{s}_i)
\right)
}{
\max(e_i,\hat{e}_i)-\min(s_i,\hat{s}_i)
}.
\label{eq:text_av_temporal_iou}
\end{equation}

A higher $\operatorname{IoU}_i$ indicates that the generated event boundaries and shot-transition timing more accurately follow the temporal structure specified by the prompt.

We subsequently evaluate three complementary cross-modal relationships within the $i$-th segment. First, Text-Video consistency measures whether the generated visual content matches the visual description $t_i^{v}$. Using ViCLIP~\cite{Wang2023InternVidAL}, the raw Text-Video similarity is computed as:
\begin{equation}
TV_i^{\mathrm{raw}}
=
\cos\left(
f_{\mathrm{V}}^{\mathrm{ViCLIP}}(V_i),
f_{\mathrm{T}}^{\mathrm{ViCLIP}}(t_i^{v})
\right).
\label{eq:text_av_tv}
\end{equation}

Here, $V_i$ denotes the visual content within the generated segment. For short segments, frames are uniformly sampled from the entire segment. For longer segments, the segment is uniformly divided into multiple temporal subsegments, and the ViCLIP similarity is independently computed for each subsegment. The highest local similarity is used as the segment-level Text-Video score, allowing the metric to identify the visual event most relevant to the prompt description.

Second, Text-Audio consistency measures whether the generated audio contains the speech, sound effect, or acoustic event specified by the audio description $t_i^{a}$. Using CLAP~\cite{Wu2022LargeScaleCL}, the raw Text-Audio similarity is calculated as:
\begin{equation}
TA_i^{\mathrm{raw}}
=
\cos\left(
f_{\mathrm{A}}^{\mathrm{CLAP}}(A_i),
f_{\mathrm{T}}^{\mathrm{CLAP}}(t_i^{a})
\right).
\label{eq:text_av_ta}
\end{equation}

Here, $A_i$ denotes the audio track corresponding to the $i$-th generated segment. Short audio segments are evaluated as a whole. For longer segments, the audio is divided into overlapping temporal windows, and the highest window-level CLAP similarity is used as the Text-Audio score.

Third, Video-Audio consistency evaluates whether the visual and acoustic events generated within the same segment are mutually coherent. We use ImageBind~\cite{girdhar2023imagebind} to extract the video and audio representations and calculate
\begin{equation}
VA_i^{\mathrm{raw}}
=
\cos\left(
f_{\mathrm{V}}^{\mathrm{ImageBind}}(V_i),
f_{\mathrm{A}}^{\mathrm{ImageBind}}(A_i)
\right).
\label{eq:text_av_va}
\end{equation}

Since the raw cosine similarities are defined within $[-1,1]$, each score is linearly normalized into $[0,1]$ using:
\begin{equation}
\eta(x)
=
\max\left(
0,
\min\left(
1,
\frac{x+1}{2}
\right)
\right).
\label{eq:text_av_normalization}
\end{equation}

The normalized Text-Video, Text-Audio, and Video-Audio scores are therefore given by:
\begin{equation}
\widetilde{TV}_i
=
\eta\left(TV_i^{\mathrm{raw}}\right),
\widetilde{TA}_i
=
\eta\left(TA_i^{\mathrm{raw}}\right),
\widetilde{VA}_i
=
\eta\left(VA_i^{\mathrm{raw}}\right).
\label{eq:text_av_normalized_scores}
\end{equation}

The segment-level Text-AV Consistency score combines temporal interval alignment with the three cross-modal consistency scores:
\begin{equation}
C_i
=
\operatorname{IoU}_i
\cdot
\frac{
\widetilde{TV}_i
+
\widetilde{TA}_i
+
\widetilde{VA}_i
}{3}.
\label{eq:text_av_segment_score}
\end{equation}

This formulation requires both temporal correctness and multimodal semantic consistency. A segment therefore receives a low score when the expected event is generated in the wrong temporal interval, even if its content is semantically relevant. Similarly, a temporally aligned segment receives a low score when its visual content, audio content, or audio-visual relationship is inconsistent with the prompt.

Finally, the video-level Text-AV Consistency score is obtained through duration-weighted aggregation. Let $d_i=e_i-s_i$ denote the intended duration of the $i$-th prompt segment. The final score is calculated as:
\begin{equation}
S_{\mathrm{Text\text{-}AV}}
=
\frac{
\sum_{i=1}^{N} d_i C_i
}{
\sum_{i=1}^{N} d_i
}.
\label{eq:text_av_final_score}
\end{equation}

The duration-weighted aggregation assigns greater importance to events that occupy longer portions of the prompt-specified narrative. Since the temporal IoU and all normalized cross-modal similarities are bounded within $[0,1]$, the final Text-AV Consistency score is also constrained to $[0,1]$. A higher score indicates that the generated visual and audio events more accurately follow the semantic content and temporal interval relationships specified by the prompt.

\section{Expert Annotation Details}
\subsection{Expert Background and Training}

To ensure the reliability and professional standard of our human evaluation, we carefully assembled a panel of expert annotators and conducted rigorous pre-annotation training. The evaluation panel consists of three independent human experts. These experts possess solid academic backgrounds and rich research experience in deep learning, particularly in Artificial Intelligence Generated Content, computer vision, and audio signal processing. Their expertise ensures they can acutely identify subtle artifacts, temporal misalignments, and semantic hallucinations that ordinary users might overlook. 

Prior to the formal evaluation of the generated videos, we conducted a pilot annotation phase. A distinct subset of 80 videos, covering various failure modes and boundary cases, was randomly selected for trial scoring. After the independent scoring, the annotators and the core authors held multiple consensus meetings to review divergent scores, clarify the boundaries of the 0 to 4 scale for each dimension, and align their subjective perceptions. This training phase effectively anchored the scoring standards.

\subsection{Scoring Criteria and Rubrics}

To ensure that the expert annotations are rigorous, reproducible, and standardized, we established detailed, dimension-specific scoring rubrics based on a strict 0 to 4 scale for all newly proposed evaluation dimensions. Notably, for several well-established and authoritative metrics incorporated into our framework, we validated only a representative subset to optimize annotation costs and establish the optimal Spearman's Rank Correlation Coefficient (SRCC) as a baseline. In this scale, 0 represents a complete failure or severe distortion, while 4 denotes flawless execution.

To illustrate our evaluation standards, we provide the specific 0 to 4 grading rubric for {\it Action Consistency} as an example. Specifically, a score of {\it 0 (Complete Mismatch)} indicates that the physical action in the video entirely contradicts the acoustic event, or the visual motion is purely an artifact of camera dynamics rather than genuine subject movement, causing complete narrative confusion. A score of {\it 1 (Severe Deviation)} is assigned when a genuine physical action is recognizable, but it fundamentally conflicts with the semantics of the audio track. A score of {\it 2 (Marginal Alignment)} signifies that the core semantic meaning of the action matches the audio, but there are numerous discernible errors in critical execution details, such as incorrect directionality, wrong target object, or severe temporal lag. A score of {\it 3 (Minor Flaws)} describes a state where the visual action predominantly matches the described acoustic event with only negligible detail deviations that do not obstruct the overall narrative logic. Finally, a score of {\it 4 (Perfect Execution)} denotes a near-perfect match, where the primary subject visually executes the exact action corresponding to the audio cue with flawless detail, natural physical movement, and accurate semantic alignment. 

Similar granular criteria were developed and rigorously applied for other dimensions, including Causality Consistency, Spatial Consistency, and Acoustic Fullness, ensuring that the subjective evaluations are consistently grounded in objective analytical constraints.

\subsection{Annotation Interface and Workflow}

To facilitate an efficient and unbiased evaluation process, we developed a dedicated annotation interface, as illustrated in Fig.~4 of the main paper. For each task, the interface displays the original textual or image-based condition alongside the generated video. Notably, to accommodate the varying optimal generation lengths of the evaluated models (which typically default to either 8 or 10 seconds), we implemented a temporally adaptive prompting strategy. Specifically, we use an 8-second prompt for models generating 8-second videos and a 10-second prompt for those generating 10-second videos. The semantic content, including both textual and audio descriptions, remains entirely identical across the two versions; only the temporal duration of individual shots is proportionally scaled. Providing these time-adapted versions is essential for fulfilling the requirements of time-sensitive evaluation dimensions, such as Text-AV Consistency, which strictly relies on precise temporal boundaries.

During the evaluation, annotators are required to play the video comprehensively, often repeatedly and at varying playback speeds, to thoroughly assess the fine-grained aspects. To ensure precise assessment, the interface provides separate scoring modules for the selected relevant dimensions, forcing annotators to evaluate the video strictly based on decoupled criteria rather than providing a vague holistic score. Furthermore, the interface features a quick-access button that allows annotators to review the specific grading rules for each dimension at any time. This design prevents potential scoring confusion or standard drift that might arise from managing numerous evaluation dimensions during annotation sessions.

\subsection{Quality Control and Inter-Rater Reliability}

Given the subjective nature of human perception, implementing robust quality control mechanisms is paramount to establishing a reliable "Ground Truth" for evaluator calibration. To address potential discrepancies, we instituted a strict divergence resolution mechanism. For each video-dimension pair, we calculate the maximum absolute difference among the scores provided by the annotators. If this difference is greater than or equal to 2 (on the 0 to 4 scale), the sample is automatically flagged for a "Conflict Resolution" review. In such cases, a senior adjudicator (one of the lead authors) reviews the sample, discusses the evaluation rationale with the involved experts, determines the final ground truth score, and subsequently refines the scoring rubrics for the respective dimension as needed. For all other non-flagged samples, the final human score is directly computed as the arithmetic mean of the three experts' ratings.

\section{Evaluator Calibration Details}

A core contribution of the HAVE framework is the systematic, human-in-the-loop calibration of automated evaluators to ensure their outputs faithfully reflect expert human perception. Rather than treating high-quality expert annotations merely as a final validation reference, we utilize them as the primary guiding signal for formulating specific domain evaluation methods. Specifically, we first establish an initial automated scoring logic and pipeline guided by human evaluation priors. Once this baseline is established, we analyze the discrepancy between the automated score $S_{auto}$ and the corresponding human judgment $S_{human}$. This comparative analysis allows experts to pinpoint specific flaws within the automated pipeline, such as inadequate computational logic or perceptual blind spots. These diagnostic insights then drive an iterative, expert-led improvement of the evaluators across three complementary levels: metric formulation, backbone selection, and parameter configuration.

Specifically, regarding metric formulation, this diagnostic feedback guides the overall logical design of the scoring pipeline, encompassing processes such as temporal segmentation, cross-modal fusion, and score aggregation. For example, we explicitly redesign the aggregation rules to ensure that brief but severe synthesis failures are not unreasonably diluted by otherwise high-quality segments; concurrently, we introduce dimension-specific normalization to more accurately reflect the nonlinear sensitivity characteristics of human perception.

Once the evaluation logic is established, we turn our attention to the model level. For samples where $S_{auto}$ substantially diverges from expert ratings, we conduct targeted failure-case analysis, focusing primarily on ambiguous perceptual cues or temporally localized inconsistencies. If the existing backbone model fundamentally fails to capture the semantic distinctions required by our evaluation framework, we replace it with a more suitable specialist or multimodal foundation model, thereby avoiding superficial parameter tuning on fundamentally inadequate representations.

Finally, at the parameter level, we precisely calibrate numerical boundaries such as modality-fusion weights, temporal pooling coefficients, and confidence thresholds to align closely with the expert annotations. For evaluators driven by Large Multimodal Models (LMMs), such as Gemini-2.5-Pro, this parameter-level calibration naturally translates into iterative prompt refinement. We systematically replace vague qualitative instructions with explicit evaluation criteria, exclusion rules, and strict decision boundaries. For instance, when assessing Causality Consistency, the evaluator is instructed to disregard unrelated visual artifacts and focus strictly on whether the observed sound plausibly originates from the visible event; similarly, for Acoustic Fullness, the prompt delineates expected frequency energy distributions to distinguish genuine spectral deficiency from stylistic production choices. This multi-level calibration procedure is repeated until the residual disagreement between automated and expert scores is minimized and ceases to exhibit systematic biases across content domains or failure types.

Consequently, the resulting calibrated evaluators act as robust, reliable proxies for expert judgment, delivering the scalability, consistency, and diagnostic granularity essential for comprehensive audio-visual model evaluation.

\section{Evaluation Agent Details}

To ensure a comprehensive diagnosis, the adaptive evaluation agent employs an iterative dimension-selection strategy that combines mandatory assessment with input condition-dependent and content-dependent routing. 

First, six dimensions are always activated because they are universally applicable to text-conditioned audio-visual generation: Image Quality, Aesthetic Quality, Acoustic Fullness, Text–Video Consistency, Text–Audio Consistency, and Text–AV Consistency. These dimensions provide a common evaluation backbone for every generated sample, regardless of its specific semantic content. Second, when speech is detected in the generated audio, the agent conditionally activates four additional speech-related audio dimensions to assess properties that are meaningful only for samples containing spoken content. Third, the agent examines the prompt for explicit stylistic requirements; when such information is present, Text–Video Style Consistency is included to measure whether the visual output faithfully follows the requested style. Finally, from the remaining fourteen conditional dimensions, the agent dynamically selects the applicable criteria by jointly analyzing the input prompt, the definition and applicability requirements of each evaluation dimension, and the specific content of the generated sample. A dimension is activated either when the relevant event or semantic relation is detected in the generated video or when the prompt specifies attributes that fall within its evaluation scope. 

This hierarchical routing mechanism ensures that every sample is assessed using a stable set of universally applicable dimensions while selectively introducing input condition-dependent and content-dependent criteria only when they are well defined and semantically relevant. By avoiding irrelevant or ambiguous evaluations, the agent reduces unnecessary computation and produces evaluation reports that are more precise, interpretable, and diagnostically informative.

\section{Motivation for HAVE-Bench}

To enable more precise and comprehensive assessment of the fine-grained dimensions defined in HAVE, we construct a dedicated benchmark rather than directly adopting existing audio-visual generation benchmarks. Most existing benchmarks are designed primarily for overall model comparison and typically contain relatively simple, single-scene samples, resulting in sparse coverage of capability-specific evaluation dimensions. Consequently, many dimensions in our taxonomy are either insufficiently represented or cannot be reliably assessed from the available content. In contrast, HAVE-Bench is deliberately designed to achieve high-density coverage of the evaluation taxonomy, such that each sample activates multiple meaningful criteria across visual quality, audio quality, audio-visual consistency, and condition consistency. Specifically, we adopt a two-shot, multi-scene design, in which each prompt describes two temporally connected yet semantically distinct shots. This setting introduces richer combinations of subjects, actions, scenes, sounds, causal relations, and shot transitions, thereby increasing the likelihood that multiple fine-grained dimensions can be evaluated within a single sample. Moreover, the multi-shot structure better reflects the compositional and temporal complexity encountered in practical audio-visual generation, where models must maintain semantic, perceptual, and cross-modal consistency not only within individual shots but also across scene transitions. As a result, HAVE-Bench provides both broader dimensional coverage and higher evaluation density, while offering a more challenging and realistic testbed for diagnosing the strengths and weaknesses of current text-to-audio-visual generation models.

\section{Computational Environment}

All metric validation experiments were conducted on NVIDIA L20Z GPUs in a Linux environment using the PyTorch framework. Benchmark videos were obtained through two complementary inference pipelines, selected according to the availability and deployment support of each evaluated model. Models with compatible ComfyUI implementations were deployed locally and executed using dedicated workflows. For models without publicly available local implementations or compatible ComfyUI workflows, we accessed their official hosted platforms through registered user accounts and submitted each benchmark prompt as an independent generation request. This protocol allowed the benchmark to include both locally deployable models and models available only through official online services. Although the generation interfaces differed across models, this distinction was limited to the video-generation stage. After generation, all resulting samples were evaluated using the same HAVE evaluation pipeline, with an identical set of metric implementations and dimension-selection procedures. Consequently, all evaluated models were compared under a unified assessment protocol, while their original and officially supported inference interfaces were retained.

% If so, you can uncomment the following line and adjust the path to include it.

\end{document}